\documentclass[sigconf,nonacm]{paper}

\usepackage{balance} %

\usepackage{enumitem}   %
\usepackage{multirow}   %
\usepackage{tabularx}   %

\setcopyright{none}
\title{Outperforming Imperfect Demonstrator: Investigating Preference Integration in Adversarial Imitation Learning}

\author{Soham Saha}
\affiliation{%
  \institution{University of Michigan-Dearborn}
  \city{Dearborn}
  \state{Michigan}
  \country{USA}
}

\author{Srijita Das}
\affiliation{%
  \institution{University of Michigan-Dearborn}
  \city{Dearborn}
  \state{Michigan}
  \country{USA}
}

\begin{abstract}
Demonstrations and preferences offer complementary forms of supervision in settings where environmental rewards are sparse or unavailable. Demonstrations provide explicit behavioral guidance, while preferences offer comparative feedback over pairs of trajectories. Most prior work assumes access to optimal teachers for single or both modalities, an assumption that is unrealistic in practice. We study the joint integration of sub-optimal demonstrations and preferences within an Adversarial Imitation Learning (AIL) framework, investigating how and at which stages preference signals derived from a sub-optimal reward model trained online or offline can most effectively complement sub-optimal behavioral demonstrations. To this end, we propose a principled multi-level integration operating at three levels: \textit{(i) data level}, where demonstration trajectories are reweighted via a preference-derived distribution; \textit{(ii) discriminator level}, where discriminator updates are softly regularized toward preference model scores to reduce the influence of sub-optimal demonstrations; and \textit{(iii) policy level}, where the value estimator is regularized to align with preference model signals, steering policy optimization toward preferred behavior. Experiments across five challenging continuous-control benchmarks from MuJoCo and Meta-World demonstrate that integration across discriminator and data significantly improves policy learning over prior non-preference and partial-preference baselines,  under highly sub-optimal dual supervision.
\end{abstract}


\newcommand{\BibTeX}{\rm B\kern-.05em{\sc i\kern-.025em b}\kern-.08em\TeX}

\newcommand{\cmark}{\ding{51}}
\newcommand{\xmark}{\ding{55}}

\begin{document}

\maketitle

\section{Introduction}
Imitation Learning (IL) aims to learn expert behavior from demonstrations without access to the reward function. Behavioral cloning (BC) directly learns a policy via supervised learning \citep{Pomerleau1991Efficient,Torabi2018BCO,Florence2021IBC}, while inverse reinforcement learning (IRL) seeks to recover the underlying reward function that explains expert behavior \citep{AbbeelNg2004Apprenticeship,Ziebart2008MaxEntIRL,Ziebart2010MaxCausalEnt,Zakka2021XIRL}. The major drawback of most prior methods is that they require access to expert demonstrations. For solving complex tasks such as robotics, which require sophisticated skills and an understanding of environmental dynamics, obtaining sub-optimal demonstrations is often a more realistic set-up; however, traditional imitation learning  typically perform poorly in such settings.

To address the challenge of learning from sub-optimal demonstrations, subsequent work has focused on inferring confidence  scores  and weighting demonstrations in the learning objective according to their estimated quality~\citep{cao2022learning,Wu2019ImperfectDemo}. Brown et al. used comparative ranking of sub-optimal demonstrations to infer the intent of the demonstrator, surpassing demonstrator performance~\citep{Brown2019TREX}. Since IL learns from demonstrations that are more explicit, an easier form of feedback is comparative signals over pairs of trajectory segments called preference that are easier to provide and have been used successfully in the literature to train reward functions \citep{Christiano2017DeepRLPreferences,Lee2021PEBBLE}. In preference-based RL, reward functions are trained using the Bradley--Terry model \citep{BradleyTerry1952} by inducing a preference distribution over the ordered rankings. 

In this work, we study how to integrate multiple modes of supervision -  demonstrations and preferences, within an adversarial imitation learning (AIL) framework. Our key insight is that preference-based reward models can act as a regularizer that mitigates imitation bias when demonstrations are sub-optimal. When a demonstrator takes an undesirable action in a given state, preference signals can discourage the learner from imitating that behavior. The reinforcement learning (RL) step in AIL allows the agent to explore beyond both sources of supervision, potentially discovering better behaviors even when the demonstrations and rewrad model are imperfect. 

We conduct this analysis in an AIL setting, where a discriminator matches expert and learner state--action distributions and induces a shaped reward used for downstream policy optimization. Prior work has combined preferences with AIL by reweighting demonstrations using an online preference-based reward model (PbRL) \citep{cao2024limited} or by introducing a preference-aligned loss to bias the discriminator \citep{taranovic2022adversarial}. In contrast to prior work, we systematically evaluate \emph{where} preference signals from an \emph{offline} or \emph{online} reward model are most effective in an \emph{off-policy} AIL framework with sub-optimal demonstrations. In our work, we introduce preference signals at three levels: (i) the data, (ii) discriminator and (iii) policy learning. 

\noindent \textbf{Contributions.} Our main contributions are as follows:
\begin{enumerate}[leftmargin=*, nosep]
\item To the best of our knowledge, we are the first to study the integration of preference signals from a pretrained PbRL model (trained offline) at all three levels of the AIL pipeline, providing a systematic analysis of where such signals can be beneficial.
\item Additionally, we systematically evaluate the integration of preference signals from an online PbRL model trained jointly with AIL  at three different levels: data, discriminator and policy.
\item We propose two preference-alignment objectives for regularizing the discriminator and policy learning stages of AIL, including a novel soft trajectory alignment coefficient loss within imitation learning. 
\end{enumerate}
We demonstrate empirically, on four challenging continuous-control tasks from MuJoCo, and one task from Meta-World that preference alignment at the discriminator level is more effective in terms of performance than other points of integration across majority of evaluated domains.
\vspace{-3mm}
\section{Related Work}
\noindent \textbf{Adversarial Imitation Learning.}
Generative Adversarial Imitation Learning (GAIL) \citep{ho2016generative} is a popular algorithm in the AIL paradigm that formulates imitation as a distribution-matching problem between expert and policy occupancy measures via adversarial training where demonstrations are collected on-policy. Later methods adopted off-policy frameworks \citep{Sasaki2019SampleEfficientIL,Kostrikov2020OPOLO,Zhu2020OffPolicyIL}, improving sample efficiency and stability of GAIL. In particular, DAC addressed distribution shift via importance sampling in the off-policy AIL setup \citep{Kostrikov2019DAC}. Other work along AIL makes adversarial training stable by limiting how much information the discriminator can
use so as to enable informative gradients~\citep{peng2018variational}, computing exact gradient of the discriminator shaped reward ~\citep{deka2023arc}, and by using diffusion model as the
discriminator to produce smooth reward for downstream policy learning~\citep{lai2024drail}. Our analysis of preference regularization is based on a DAC-style skeleton, using an off-policy TD3 learner and omitting importance weighting, consistent with the empirical setting in DAC. We use sub-optimal demonstrations in contrast to the above-mentioned work that uses expert demonstrations.

\noindent \textbf{Learning from sub-optimal demonstrations.}
Prior work in imitation learning has addressed noisy or mixed-quality demonstrations \citep{Sasaki2021NoisyBC,Yue2024DiverseOfflineIL}, or unlabeled mixtures of demonstrations of varying quality \citep{Wang2021WGAIL,Wang2021MultiAgentMixedQuality}. Confidence-augmented approaches infer confidence scores or relative rankings from unlabeled demonstrations with different sub-optimal policies \citep{Wu2019ImperfectDemo,zhang2021confidence,Brown2019BetterThanDemo}. Self Imitation Learning \citep{oh2018self,guo2018generative} improves learning efficiency of actor-critic algorithms by filtering good agent experiences from past data using an imitation objective. Self-Adaptive Imitation Learning (SAIL) \citep{zhu2022self} extends the AIL framework to the setting of sub-optimal demonstrations by adaptively augmenting the demonstration set with higher-quality trajectories generated by the agent, thereby partially mitigating the effects of demonstrator sub-optimality. Our evaluation framework builds on SAIL and further assumes access to a sub-optimal preference-based reward model, whose role we systematically study at multiple levels within the learning framework.

\noindent \textbf{Preference-Based RL.}
Preference-Based RL (PbRL) \citep{wirth2017survey} uses pairwise preference supervision from teachers to learn a reward function. Christiano et al. \citep{Christiano2017DeepRLPreferences} demonstrated that deep reward models trained from trajectory comparisons can successfully guide policy optimization. T-REX, PEBBLE, and related extensions made preference learning efficient with entropy-regularized RL and unsupervised pretraining \citep{Lee2021PEBBLE,Haarnoja2018SAC}. SURF and RUNE further refined reward modeling under limited feedback \citep{Park2022SURF,Lee2021bRUNE}. In this work, we leverage a sub-optimal PbRL teacher within an AIL framework to better understand how such supervision can guide policy learning.

\noindent \textbf{Integrating demonstrations and Preference-Based RL.}
Prior work has explored combining demonstrations and preferences to various extents. Jeon et al. \citep{jeon2020reward} proposed a unified theoretical formalism for interpreting multi-modal feedback including demonstrations as reward functions. B{\i}y{\i}k et al.\citep{Biyik2021DiverseFeedback} adopted Bayesian inference to refine reward estimates using preferences following demonstration-based priors. Ibarz et al.\citep{Ibarz2018RewardFromDemonstrationsAndPreferences} used demonstrations for policy bootstrapping followed by preference-based RL refinement. Chen et al.\citep{Chen2020PrefPretrain} learned reward functions from ranked sub-optimal demonstrations using AIL to collect preferences. Zhang et al.\citep{zhang2021confidence} inferred state--action confidence scores from trajectory rankings. Taranovic et al.\citep{taranovic2022adversarial} integrated preference loss into the discriminator objective of AIL, improving efficiency. Sekhari et al. \citep{Sekhari2023PrefBanditsIL} provided regret analysis for IL with preference queries. Recent work by Cao et al. \citep{cao2024limited} integrates an online PbRL model into an AIL framework. 
Our goal is \emph{to systematically evaluate how and where can a  PbRL model (trained offline or online)  be most effectively integrated within AIL to enable effective learning beyond the performance of multiple sub-optimal modes of supervision}.

\section{Background}
\label{sec:background}

\noindent \textbf{Adversarial Imitation Learning.}
The Adversarial Imitation Learning (AIL) framework \citep{ho2016generative} learns a policy directly from expert demonstrations by framing imitation as a two-player adversarial game between a discriminator and a policy.

\noindent \textit{Discriminator.}
The discriminator $D_\psi:\mathcal{S}\times\mathcal{A}\to(0,1)$ is trained to distinguish between expert-generated demonstrations and agent-generated demonstrations by interacting with the environment. The loss function of the discriminator is
\begin{equation}
\label{eq:disc_loss}
\mathcal{L}_D(\psi)=
\mathbb{E}_{(s,a)\sim \rho_T}\!\left[-\log D_\psi(s,a)\right]
+
\mathbb{E}_{(s,a)\sim \rho_B}\!\left[-\log \bigl(1-D_\psi(s,a)\bigr)\right],
\end{equation}
where $\rho_T$ and $\rho_B$ denote the expert's and learner's state-action distributions, respectively. The discriminator approximates the log-density ratio between these two distributions, which is used to define a reward function for the underlying policy optimization. In off-policy AIL frameworks like SAIL \citep{zhu2022self}, an additional exploration objective is added to maximize the divergence of the current learner policy from all prior policies.

\noindent \textit{Imitation reward.}
The discriminator likelihood score is converted into a reward function,
\begin{equation}
\label{eq:imitation_reward}
r_D(s,a) = -\log~\!\bigl(1 - D_\psi(s,a)\bigr),
\end{equation}
which gives high reward to states and actions that match the teacher's visitation distribution $\rho_T$ and less reward to the state-action pairs that match the student's visitation distribution $\rho_B$ at the beginning of learning.

\noindent \textit{Policy optimization.}
The RL agent uses the imitation reward to learn a policy that generates state-action pairs increasingly matching those of the expert, thereby fooling the discriminator. In off-policy AIL frameworks like SAIL, any off-policy actor-critic algorithm (DDPG, TD3, etc.) is used to learn the learner policy $\pi_\theta$. The critic mean-squared Bellman error is
\begin{equation}
\label{eq:critic_loss}
\mathcal{L}_Q(\omega)=\mathbb{E}_{(s,a,r_D,s') \sim \mathcal{B}_\pi}
\left[(Q_{\omega}(s,a)-t)^2\right],
\end{equation}
where $Q_{\omega}$ is the critic Q-function. The target is $t=r_D + \gamma(1-d) Q_{\bar\omega}(s',\pi_{\bar \theta}(s'))$, where $Q_{\bar\omega}$ is the target Q-network, $d$ is the terminal state indicator, and $\pi_{\bar \theta}$ is the target actor network. The actor maximizes $\mathbb{E}_{s \sim \mathcal{B}_\pi}[Q_{\omega}(s,\pi_\theta(s))]$.

\paragraph{Preference-Based Reinforcement Learning.}
PbRL aims to learn a reward function from preferences over pairs of trajectory segments \citep{Christiano2017DeepRLPreferences} without access to ground-truth reward. A reward model is trained from a preference dataset $\mathcal{P}=\{(\tau_i^0,\tau_i^1,y_i)\}_{i=1}^{N_P}$, where $(\tau^0,\tau^1)$ are trajectory segments and $y\in\{0,1\}$ indicates which trajectory segment is preferred. A preference label of $0$ denotes the preference $(\tau^0 \succ \tau^1)$ and $1$ denotes $(\tau^0 \prec \tau^1)$. PbRL learns a reward function $R_\phi$ parameterized by $\phi$ that models the preference by defining a distribution over trajectory rankings as per the Bradley--Terry model \citep{BradleyTerry1952}:
\begin{equation}
P(\tau_0 \succ \tau_1)
=
\frac{e^{\left(\sum_{t=0}^{T} R_\phi(s_t^0,a_t^0)\right)}}
{e^{\left(\sum_{t=0}^{T} R_\phi(s_t^0,a_t^0)\right)}+e^{\left(\sum_{t=0}^{T} R_\phi(s_t^1,a_t^1)\right)}}.
\end{equation}
The reward model $R_\phi$ is trained by minimizing the cross-entropy loss between the ground-truth and predicted preference:
\begin{equation}
\label{eq:preference_loss}
\mathcal{L}_{\mathrm{r}}(\phi)
= - \mathbb{E}_{(\tau^{0}, \tau^{1}, y)\sim \mathcal{P}}
\Big[
y \log P(\tau^{1} \succ \tau^{0})
+ (1-y)\log P(\tau^{0} \succ \tau^{1})
\Big].
\end{equation}
\vspace{-20pt}
\section{Methodology}
In this work, we systematically evaluate the impact of using a sub-optimal reward model trained from human preferences inside an off-policy AIL framework. In the following section, we introduce the problem setup and the various types of preference alignment loss considered within this framework.

\subsection{Problem Setup}
\label{sec:problem}
We consider an infinite-horizon discounted Markov decision process (MDP) $\mathcal{M}=(\mathcal{S},\mathcal{A},P,\gamma,R)$ where $\mathcal{S}$ refers to the state space, $\mathcal{A}$ to the action space, $P$ denotes the transition probability, $R:\mathcal{S}\times\mathcal{A}\to\mathbb{R}$ denotes the reward function, and $\gamma\in(0,1)$ denotes the discount factor.

\noindent \textbf{Given.}
An agent that has access to (1) an MDP with a trajectory-level return $G_\tau$\footnote{$G_\tau$ refers to the ground-truth trajectory-level return and $G_\phi(\tau)$ denotes the return as estimated by the reward model $R_\phi$.}, (2) a demonstration dataset $\mathcal{D}_T=\{\tau^{(i)}\}_{i=1}^{N_D}$ collected by an unknown sub-optimal teacher policy $\pi_T$, and (3) a reward model $R_\phi$ trained (online or offline) from preferences that is sub-optimal with respect to the optimal policy on the specified task.

\noindent \textbf{Assumptions.}
The agent does not observe the per-step reward $r \sim R$ and $G_\tau$ during training; they are solely used for evaluation. In addition, sub-optimal demonstrations are assumed to be available only at the start of training, whereas the reward model $R_\phi$ is accessible throughout training.

\noindent \textbf{Objective.}
The goal is to learn a policy $\pi_\theta$ that is close to the optimal policy $\pi^*$ with access to sub-optimal teachers of different modalities while surpassing both the demonstrator policy $\pi_T$ and the policy induced by the sub-optimal reward model $R_\phi$.

\subsection{Proposed Methodology}
\label{sec:method}
Our central insight is that a preference-based reward model $R_\phi$ should be used not as a replacement for the discriminator reward, but as a regularizer at different levels to reduce imitation bias from sub-optimal demonstrations. In AIL, the discriminator induces a reward that encourages the learner to match the demonstrator policy. Consequently, if the demonstrator is sub-optimal, the induced reward may propagate demonstrator-specific errors and bias the learned policy toward sub-optimal behavior. We therefore investigate how preference signals from $R_\phi$ can be integrated at different levels of the AIL framework to mitigate this imitation bias and assess their effect on learning performance.

We evaluate a sub-optimal reward model trained from preference inside an offline AIL framework (SAIL) proposed by \citep{zhu2022self}, whose core components are discussed in Section~\ref{sec:background}. We consider two variants of reward model training: (1) pre-trained offline prior to AIL, and (2) trained online jointly with AIL. We define a trajectory-level discounted return from the reward model as follows:
\begin{equation}
\label{eq:traj_pref_score}
G_\phi(\tau) = \sum_{t=0}^{T-1} \gamma^t \, R_\phi(s_t,a_t),
\end{equation}
where $R_\phi(s_t,a_t)$ denotes the reward score assigned by the sub-optimal reward model, trained as per Equation~\eqref{eq:preference_loss}. While such predictions may be noisy and differ in scale from the ground-truth reward, they can still serve as an effective ranking signal for state-action pairs, provided they are sufficiently correlated with the true return. We discuss three different ways in which signals from $R_\phi$ can be integrated within the AIL framework.

\subsubsection{Preference Regularization for Correcting Sub-Optimal Demonstrations}
We use preference scores to induce a weighted trajectory distribution over the sub-optimal demonstration buffer $\mathcal{B}_T$. Specifically, each trajectory $\tau$ is assigned a weight via a softmax over its cumulative preference return score $G_\phi(\tau)$:
\begin{equation}
\label{eq:weight_softmax}
w(\tau)=\frac{\exp\!\left(G_\phi(\tau)/\beta\right)}{\sum_{\tau' \in \mathcal{B}_T} \exp\!\left(G_\phi(\tau')/\beta\right)},
\qquad
\sum_{\tau \in \mathcal{B}_T} w(\tau)=1,
\end{equation}
where $\beta > 0$ is a temperature parameter controlling the concentration of mass: as $\beta \to 0$, the distribution collapses onto the highest-ranked trajectories, whereas larger $\beta$ yields a higher-entropy distribution with broader coverage of the demonstration set. This construction is similar to \citep{cao2024limited}, which employs preference-based reweighting to balance trajectory quality and diversity.

The discriminator loss under this reweighted demonstration distribution is given by
\begin{equation}
\label{eq:disc_weighted}
\begin{aligned}
\mathcal{L}_D^{W}(\psi)=
&\;\mathbb{E}_{(s,a)\sim \rho_T}\!\left[-w(s,a)\log D_\psi(s,a)\right] \\
&+ \mathbb{E}_{(s,a)\sim \rho_\pi}\!\left[-\log \bigl(1-D_\psi(s,a)\bigr)\right]
\end{aligned}
\end{equation}
where $w(s,a)=w(\tau)$ for all $(s,a)\in\tau$, i.e., each state-action pair has the same weight as its trajectory. Under this formulation, trajectories assigned higher preference scores contribute more toward the discriminator update, while lower-quality trajectories are down-weighted. This guides the discriminator parameters toward preferred demonstrations and reduces the influence of sub-optimal transitions on downstream policy learning.

When preference signals are imperfect, softmax reweighting
acts as a soft gating mechanism, ensuring that no
demonstration is entirely discarded. Furthermore, the
temperature parameter $\beta$ controls the sensitivity
of the weighted discriminator objective to errors in the
preference-based reward model. We formalize this
robustness property by establishing an upper bound on
the deviation in discriminator loss induced by
inaccurate trajectory scores.

\noindent\textbf{Proposition 1
(Sensitivity to Preference-Score Errors).}
Let $\mathcal{B}_T = \{\tau_i\}_{i=1}^{N}$ denote the
teacher buffer, and let $g_i = G_\phi(\tau_i)$ and
$g_i^* = G^*(\tau_i)$ represent the learned and
reference (optimal) trajectory scores, respectively.
Define the score estimation error as
$\delta_i = g_i - g_i^*$ and its range as
$\Delta_G = \max_i \delta_i - \min_i \delta_i$.
Let
$L_{\ell}(\psi) = \max_i \ell_i(\psi)
- \min_i \ell_i(\psi)$
denote the range of per-trajectory discriminator
losses, where
$\ell_i(\psi) =
\mathbb{E}_{(s,a)\sim\tau_i}
[-\log D_\psi(s,a)]$.

\noindent For $\beta > 0$, let $\mathcal{L}_D^W(\psi)$ and
$\mathcal{L}_D^*(\psi)$ denote the discriminator
loss functions obtained using softmax weights derived
from the learned and reference trajectory scores,
respectively, with the learner term held fixed.
Then,
\begin{equation}
\label{eq:robustness_bound}
\left|
\mathcal{L}_D^W(\psi)
-
\mathcal{L}_D^*(\psi)
\right|
\leq
\frac{L_{\ell}(\psi)\,\Delta_G}{4\beta}.
\end{equation}

\noindent The bound establishes that the deviation in the
discriminator objective is controlled by the range of
reward-score estimation errors and the softmax
temperature $\beta$. For fixed trajectory scores
and discriminator parameters, increasing $\beta$
tightens the upper bound, thereby reducing
sensitivity to imperfect preference estimates.
\footnote{The complete proof
is provided in Section~\ref{sec:proof} of the Appendix.}

\subsubsection{Preference Regularization for Discriminator Alignment}
In this variant, we explore how the preference reward scores can be used to align the discriminator parameters with the reward scores from $R_\phi$. The two types of preference alignment loss used are:
\begin{itemize}[leftmargin=*]
\item[1.] \textbf{Preference alignment loss.}
We regularize the discriminator so that the trajectory-segment scores as per the discriminator model are aligned with the preferences induced by the reward model, trained either offline or online. Specifically, for trajectories in the teacher buffer $\mathcal{B}_{T}$, we sample pairs of full trajectories $(\tau_i,\tau_j)$, and assign preference labels using $R_\phi$ as
\begin{equation}
\label{eqn:ground_truth_label}
y(\tau_i,\tau_j)=
\begin{cases}
+1 & \text{if } G_\phi(\tau_i) > G_\phi(\tau_j),\\
-1 & \text{if } G_\phi(\tau_i) < G_\phi(\tau_j),\\
0 & \text{otherwise.}
\end{cases}
\end{equation}
where $G_\phi(\tau)$ denotes the discounted return of trajectory $\tau$ under the reward model $R_\phi$, computed as per Equation~\eqref{eq:traj_pref_score}. We define the discriminator score of a trajectory segment as:
\begin{equation}
\label{eq:disc_seg_return}
G_\psi(\tau)=\sum_{t=0}^{|\tau|-1} r_D(s_t,a_t),
\end{equation}
where $r_D(s_t,a_t)$ is the discriminator reward at step $t$ as per Equation~\eqref{eq:imitation_reward}.

Using these trajectory-level scores, we define a preference-alignment loss over trajectory pairs $(\tau^+,\tau^-)\sim\mathcal{P}$, where $\tau^+$ is preferred to $\tau^-$ according to $R_\phi$, as
\begin{equation}
\label{eq:pref_loss}
\mathcal{L}_P(\psi)
=
\mathbb{E}_{(\tau^+,\tau^-)\sim\mathcal{P}}
\left[
-\log \sigma\!\left(G_\psi(\tau^+) - G_\psi(\tau^-)\right)
\right],
\end{equation}
where $\sigma(\cdot)$ denotes the sigmoid function. This loss encourages the discriminator to assign higher scores to trajectories preferred by the reward model. A similar loss was used by \citep{taranovic2022adversarial} inside an AIL framework; however, they used expert demonstrations and updated a log-ratio density estimator. The final preference-aligned discriminator loss is given by
\[
\mathcal{L}_D^{P}(\psi)
=
\mathcal{L}_D(\psi)
+
\lambda_P \mathcal{L}_P(\psi),
\]
where $\lambda_P$ controls the strength of preference-based regularization.

\item[2.] \textbf{Soft Trajectory Alignment Coefficient loss.}
Here, we regularize the discriminator loss using the soft differentiable trajectory alignment coefficient loss proposed by \citep{muslimani2026trajectory}. This loss is a smooth approximation of the Trajectory Alignment Coefficient (TAC), which is based on Kendall's Tau-b \citep{kendall1945treatment} and measures agreement between ranked samples. The Soft-TAC objective is defined as
\begin{equation}
\widetilde{\sigma}_{\mathrm{TAC}}(R_\phi,D_\psi)
=
\mathbb{E}_{(\tau_i,\tau_j,y)\sim \mathcal{P}}
\Big[
y \cdot \tanh\!\big(\alpha\, \Delta G_\psi(\tau_i,\tau_j)\big)
\Big],
\end{equation}
where $y$ denotes the preference label defined in Equation~\eqref{eqn:ground_truth_label}, $\Delta G_\psi(\tau_i,\tau_j)$ is the difference between discriminator segment scores computed as per Equation~\eqref{eq:disc_seg_return}, and $\alpha$ is a hyperparameter controlling the sensitivity of the alignment term to score differences. The $\tanh$ function serves as a smooth approximation to the sign function. We incorporate this alignment term into the discriminator objective as
\[
\mathcal{L}_D^{\mathrm{TAC}}(\psi)
=
\mathcal{L}_D(\psi)
+
\lambda_T \Bigl(1-\widetilde{\sigma}_{\mathrm{TAC}}(R_\phi,D_\psi)\Bigr),
\]
where $\lambda_T$ controls the strength of the Soft-TAC regularization between the discriminator and the reward model.
\end{itemize}

\subsubsection{Preference Regularization for Policy Alignment}
In this variant, the policy learning is aligned with the preference score from the preference-based reward model. We adapt the same preference-aligned loss function as described in the previous subsection, but add it to the critic loss to regularize policy learning. Similar to the discriminator score, we define the Q-value score with respect to the Q-function as
\[
G_\omega(\tau)=\sum_{t=0}^{|\tau|-1} Q_\omega(s_t,a_t),
\]
where $Q_\omega(s_t,a_t)$ is the Q-value at step $t$ as computed in Equation~\eqref{eq:critic_loss}. Using this score, the preference-aligned score with respect to the Q-function is computed as
\begin{equation}
\label{eq:pref_loss_q}
\mathcal{L}_P(\omega)
=
\mathbb{E}_{(\tau^+,\tau^-)\sim\mathcal{P}}
\left[
-\log \sigma\!\left(G_\omega(\tau^+) - G_\omega(\tau^-)\right)
\right],
\end{equation}
where $\sigma(\cdot)$ denotes the sigmoid function and $\tau^+$ and $\tau^-$ refer to the preferred and non-preferred trajectories according to the reward model $R_\phi$, respectively.\\

\noindent \textbf{Adaptive augmentation of teacher demonstrations.}
After the discriminator and RL learning steps are updated, periodically $m$ recent trajectories from the learner replay buffer $\mathcal{B}_\pi$ are scored using the trajectory-level ground-truth return or scores from the reward model $R_\phi$, and the top-$k$ fraction (or, equivalently, those exceeding a quantile threshold $q$) are added to the teacher demonstration buffer. Within the AIL framework, this is the only stage where sparse trajectory-level feedback is used to rank learner-generated trajectories. This adaptive augmentation progressively improves the quality of the teacher buffer as the learner begins to generate trajectories that outperform the original sub-optimal demonstrations.
\begin{table}[t]
\centering
\scriptsize
 \captionsetup{skip=2pt}
\caption{Demonstrator and reward-teacher details across MuJoCo and Meta- World environments. \textbf{RM Ret.} refers to the mean normalized return (NR) of the pretrained reward model; \textbf{Demo Ret} denotes the mean NR of demo teacher and \textbf{Demo Oracle} denotes the mean NR of an optimal TD3 agent for MuJoCo and SAC agent for Meta-World reach trained using ground-truth reward.}
\label{tab:suboptimality}
\setlength{\tabcolsep}{1pt}
\small{
\begin{tabular}{lcccccc}
\toprule
\textbf{Env} & \textbf{\# Demo} & \textbf{RM Ret. }  & \textbf{RM Oracle} & \textbf{Demo Ret} & \textbf{Demo Oracle} \\
\midrule
HalfCheetah-v2 & 4   & 0.46  & 0.98 & 0.67  & 1 \\
Ant-v2         & 10  & 0.16  & 0.79 & 0.20 & 1 \\
Swimmer-v2     & 4   & 0.30  & 0.96  & 0.33  & 1  \\
Walker2d-v2    & 10  & 0.34 & 0.81 & 0.31 & 1 \\
Reach-v2    & 30  & 0.62 & 0.98 & 0.55 & 1 \\
\bottomrule
\end{tabular}%
}
\vspace{-4mm}
\end{table}
\section{Experiments and Results}
The experiments are designed to answer the following research questions:

\noindent \textbf{R1.} Does integrating preference-based models (trained offline and online) improve learning performance as compared to the AIL baseline (SAIL) that does not use preferences?

\noindent \textbf{R2.} How do the proposed preference-integration strategies compare against a preference-augmented baseline (PAIL) that incorporates preferences only at the demonstration level (data)?

\subsection{Experimental Setup}

We evaluate our method on a suite of continuous-control locomotion tasks from the MuJoCo benchmark \citep{todorov2012mujoco} and Meta-World \citep{yu2020metaworld}. Specifically, we consider five challenging domains: \textit{HalfCheetah-v2}, \textit{Walker2d-v2}, \textit{Ant-v2}, \textit{Swimmer-v2} and Meta-World \textit{Reach-v2}\footnote{Additional experiments on Meta-World domain Push-v2 can be found in appendix.}. Following prior work~\citep{zhu2022self}, we consider no access to the ground-truth reward, except at the demonstration augmentation level where a sparse trajectory-level return is considered for comparison\footnote{Our implementation uses the official codebase of Zhu et al.~\cite{zhu2022self} adapted in Pytorch. The official codebase of PAIL was unavailable;  we implemented our own version}. All the results are averaged over five runs\footnote{Hyper-parameters for the algorithms are listed in Table~\ref{tab:appendix_td3_hyperparams},~\ref{tab:appendix_discriminator_settings} and
~\ref{tab:appendix_online_rm_settings} respectively in the Appendix}.

\noindent \textbf{Performance metric.}
For all experiments following \citep{cao2024limited}, we report the normalized average return. The learnt policy is evaluated every 10k environment steps using 100 evaluation episodes.
Pairwise performance comparisons over five runs were conducted using the Mann--Whitney U test; $p$-values for all comparisons are reported at significance threshold of $\alpha = 0.05$.

\noindent \textbf{Teacher details.}
Table~\ref{tab:suboptimality} summarizes the mean normalized return of the demonstrator policies and reward models compared to the oracle teacher.
\noindent \textbf{Demonstrator.}
For each domain, we collect initial demonstrations generated by a sub-optimal TD3 agent for MuJoco and by a sub-optimal SAC agent for Meta-World.  We trained an offline TD3 and SAC agent for less training steps and saved the corresponding checkpoint following prior work ~\citep{cao2022learning}. The sub-optimal teacher has a normalized return between $0.20 - 0.70$.

\noindent \textbf{Reward model.}
We train two types of reward models from preferences: (1) online and (2) offline. Both are trained using the PbRL algorithm PEBBLE \citep{Lee2021PEBBLE}. We report the offline reward model performance which is sub-optimal in Table~\ref{tab:suboptimality}. The online reward model is trained jointly within the AIL framework; so it's final performance varies across the different algorithms.

\noindent \textbf{Baselines.}
The primary baselines for evaluating our research questions are (1) \textbf{SAIL}\citep{zhu2022self}, a non-preference-based AIL framework, and (2) \textbf{PAIL}\citep{cao2024limited}, which integrates preferences from a reward model trained online to reweight the teacher demonstrations analogous to our data-level integration within AIL . 

Table~\ref{tab:algorithm_summary} refers to the different variants of SAIL and PAIL used for our experiments. One type of preference loss is added at either the data-level; discriminator level (denoted by 'D' at the end ) or critic level (denoted by 'Q' at the end). For the different preference variants for SAIL, we use trajectory level ground truth return for demonstration augmentation for fair comparison against SAIL. For PAIL variants, we consider reward score from the reward model for augmentation for fair comparison. PAIL-G refers to adding preference loss at the data level; but with ground truth return for augmentation. We have an online and an offline variant for all the preference aligned algorithms as listed the table.

\begin{table}[t]
\centering
\scriptsize
\captionsetup{skip=2pt}

\caption{Summary of algorithm variants across integration dimensions. \ding{51} indicates the component is active and \ding{55} indicates it is absent. \textbf{Data} denotes preference-based trajectory reweighting at the data level. \textbf{Pref. Align. Loss} denotes the addition of a preference alignment loss applied at either the discriminator (D) or critic (Q) level. \textbf{Soft TAC Loss} denotes the addition of a soft TAC loss at the discriminator (D) level. \textbf{Augmentation} indicates the source of reward signal used for data augmentation: ground-truth reward or learned reward model (RM).}
\label{tab:algorithm_summary}
\setlength{\tabcolsep}{2pt}
\small{
\begin{tabular}{lcccccc}
\toprule
\multirow{2}{*}{\textbf{Algorithm}}
& \multirow{2}{*}{\textbf{Data}}
& \multicolumn{2}{c}{\textbf{Pref. Align. Loss}}
& \multicolumn{1}{c}{\textbf{Soft TAC Loss}}
& \multirow{2}{*}{\textbf{Augmentation}} \\
\cmidrule(lr){3-4} \cmidrule(lr){5-5}
& & \textit{Disc. (D)} & \textit{Critic (Q)} & \textit{Disc. (D)} & \\
\midrule
SAIL~\citep{zhu2022self}    & \xmark & \xmark & \xmark & \xmark & Ground truth \\
SAIL-PREF-D                 & \xmark & \cmark & \xmark & \xmark & Ground truth \\
SAIL-TAC-D                  & \xmark & \xmark & \xmark & \cmark & Ground truth \\
SAIL-PREF-Q                 & \xmark & \xmark & \cmark & \xmark & Ground truth \\
PAIL-G                        & \cmark & \xmark & \xmark & \xmark & Ground truth \\
\midrule
PAIL~\citep{cao2024limited} & \cmark & \xmark & \xmark & \xmark & RM \\
PAIL-PREF-D                 & \cmark & \cmark & \xmark & \xmark & RM \\
PAIL-TAC-D                  & \cmark & \xmark & \xmark & \cmark & RM \\
PAIL-PREF-Q                 & \cmark & \xmark & \cmark & \xmark & RM \\
\bottomrule
\end{tabular}%
}
\vspace{-4mm}
\end{table}

\subsection{Results and Analysis}
\begin{figure*}[t]
\centering
\includegraphics[width=\textwidth]{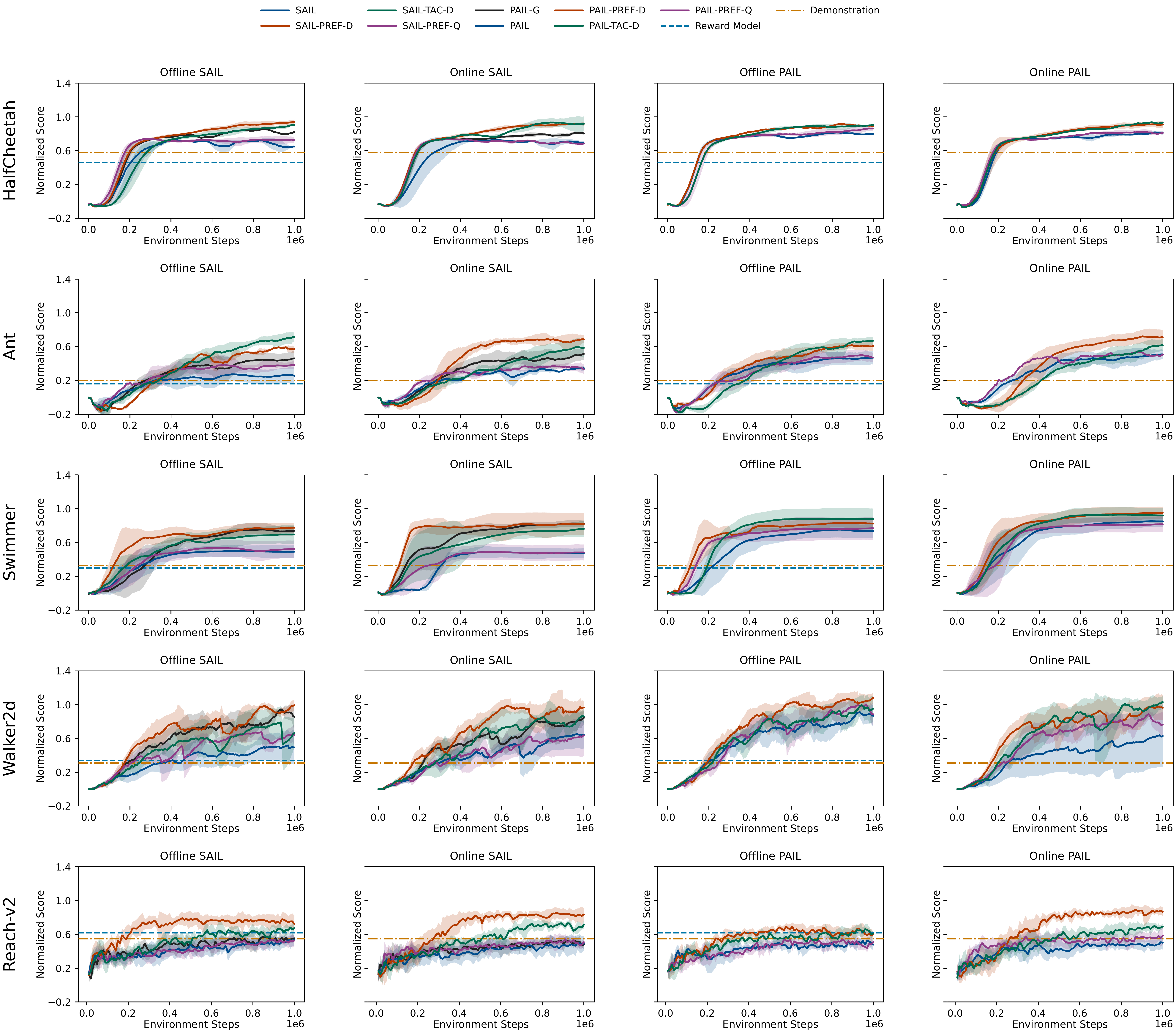}
\caption{Normalized average return of offline and online SAIL and PAIL based  algorithms across MuJoCo and Meta-World environments. Preference-guided variants consistently outperform their corresponding baselines across most settings. Dashed blue and orange lines denote the reward model and demonstrator performance, respectively.}
\label{fig:sail_all_envs}
\vspace{-15pt}
\end{figure*}
\textbf{R1.}
We compare the preference-augmented versions of SAIL against vanilla SAIL for all domains as shown in Figure~\ref{fig:sail_all_envs}. In all figures, the x-axis denotes the number of environment steps and the y-axis denotes the normalized average return. 

\noindent \textbf{Offline SAIL.} The \textit{Offline SAIL} column in Figure~\ref{fig:sail_all_envs} refers to the SAIL variants where the reward model is pre-trained offline. As seen from the plots, SAIL-PREF-D and SAIL-TAC-D consistently outperform SAIL (denoted in blue) for all the domains ($p < 0.05$)  demonstrating that adding preference signals to guide the discriminator leads to better performance. 

For majority domains(4/5), we also note that PAIL-G consistently outperforms SAIL 
($p<0.05$), confirming that adding preference signals to inform trajectory weights at the data level helps sample demonstrations consistent with the preference model. PAIL-G's poor performance on the Meta-World Reacher task can be attributed to a misalignment between episodic returns and task success, whereby high-return trajectories do not necessarily correspond to successful task completion, as also noted in prior work~\cite{dance2021conditioned}.

For most domains (3/5), we also observe that the preference signal usually does not help when it is added to the critic loss, and there is no statistically significant difference in performance between SAIL and SAIL-PREF-Q variants. One possible reason is that the preference loss enforces relative ordering of trajectory segments, which can be satisfied even if multiple per-step q-values are incorrect, as long as the return ordering matches. Thus, bootstrapping error can reduce the impact of the preference signals.

\begin{figure*}[t]
\centering
\includegraphics[width=\textwidth]{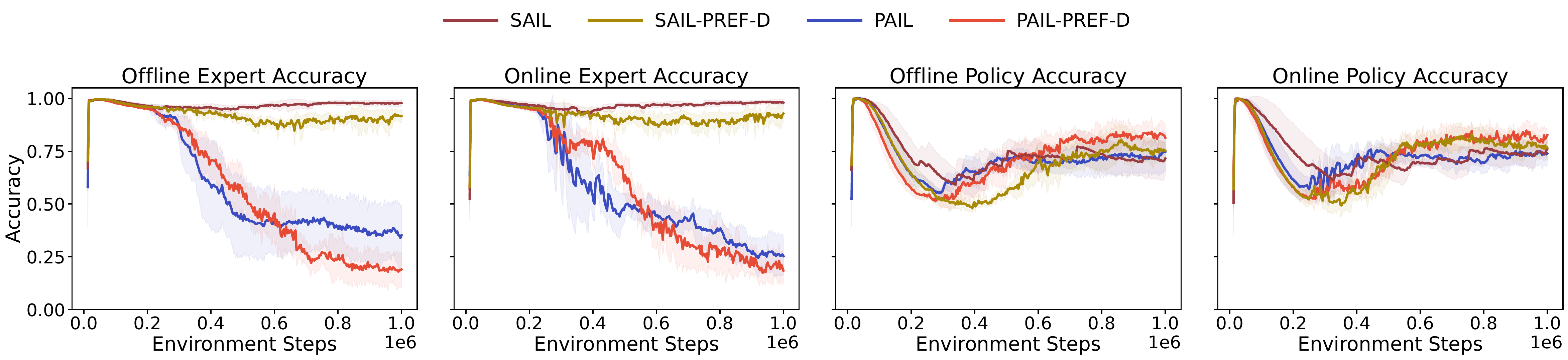}
\caption{Discriminator accuracy for offline and online SAIL and PAIL based variants for Half Cheetah. Expert Accuracy denotes the proportion of expert transitions identified as experts and policy accuracy denotes the proportion of agent transitions identified as policy.}
\label{fig:disc_accuracy}
\vspace{-10pt}
\end{figure*}

\noindent \textbf{Online SAIL.} The results of the online training of the reward model are shown in the \textit{Online SAIL} column of Figure~\ref{fig:sail_all_envs}. Consistent with the previous finding, we see that the preference variants of SAIL including SAIL-PREF-D and SAIL-TAC-D outperform vanilla SAIL ($p<0.05$) for all domains. The data-level integration variant PAIL-G outperforms vanilla SAIL for majority domains (4/5) with statistical significance  ($p<0.05$) except Reacher, and as before SAIL-PREF-Q does not lead to any effective gain in performance over vanilla SAIL.
These findings answer \textbf{R1} affirmatively: preference signals from models trained offline or online provide useful guidance within the AIL framework at multiple levels.

Our results across all domains indicate that incorporating preference signals at the discriminator level is generally more effective than integrating them at either the data level or the critic level. We also observe no statistically significant performance difference between the two discriminator-level alignment objectives (\textsc{SAIL-PREF-D} and \textsc{SAIL-TAC-D}). However, in Swimmer, Walker2d and Reach, SAIL-PREF-D is  statistically significant in performance than SAIL-TAC-D for both offline and online SAIL ($p<0.05$ for both variants).\\
\noindent \textbf{R2.}
To answer R2, we compare the preference augmented versions of PAIL at different levels as shown in Figure~\ref{fig:sail_all_envs}. 

\noindent \textbf {Offline PAIL.} The \textit{Offline PAIL} column of Figure~\ref{fig:sail_all_envs} denotes the results of the PAIL variants with pre-trained offline reward model.
From the plots, we observe that for all domains, adding preference loss in at least one level helps improve performance compared to PAIL. At the discriminator level, we observe that adding preference loss (PAIL-PREF-D and PAIL-TAC-D) yields significantly better mean normalized score as compared to PAIL for all domains ($p < 0.05$). PAIL-PREF-D is superior in performance to PAIL-TAC-D in Walker2d and Reacher, whereas PAIL-TAC-D shows significant improvement in Ant  and Swimmer. 

PAIL-PREF-Q does not show significant improvement over PAIL in most domains except in Swimmer, where it jumpstarts and reaches the same performance as PAIL early in training. This is because PAIL-PREF-Q exhibits significantly higher discriminator entropy than vanilla PAIL early in training enabling the jumpstart.

\noindent \textbf {Online PAIL.}
The \textit{Online PAIL} column of Figure~\ref{fig:sail_all_envs} denotes the results of the PAIL variants using the online reward model trained jointly during policy learning. From the plots, we observe that incorporating preference-based objectives at atleast one level  improves performance over the baseline PAIL across all environments. In particular, discriminator-level preference alignment methods (PAIL-PREF-D and PAIL-TAC-D) consistently achieve higher normalized scores compared to PAIL across all domains ($p < 0.05$).

Among the discriminator-level approaches, PAIL-PREF-D demonstrates stronger performance than PAIL-TAC-D in Ant and Reacher ($p < 0.05$). In the other domains, both algorithms exhibit similar performance showing no statistically significant difference. 

Consistent with the offline observations, the Q-function-level preference integration method (PAIL-PREF-Q) does not show a clear pattern; showing better performance relative to the baseline PAIL ($p<0.05$) for domains like Walker-2D and showing early jumpstart in domains like Ant. 
To answer \textbf{R2} , the results suggest that integrating preference information directly at the discriminator level is the most effective strategy in both the offline and online reward-model setting of PAIL thus answering \textbf{R2} .\\

\noindent \textbf{Discriminator Accuracy.} To analyze further, we logged the expert and policy accuracy of SAIL, PAIL and their respective preference alignment variants SAIL-PREF-D and PAIL-PREF-D  for Half Cheetah domain as shown Figure~\ref{fig:disc_accuracy}. Expert accuracy denotes the fraction of expert transitions correctly classified by the discriminator as expert, and policy accuracy denotes the fraction of learner transitions correctly classified as learner. The goal of the AIL policy is to generate transitions so that the discriminator is fooled; i.e. it cannot distinguish between expert and learner samples. At convergence, both expert and policy accuracy should be $\approx 0.5$.

In SAIL and SAIL-PREF-D (both online and offline), the discriminator maintains consistently high expert accuracy ($\approx 0.95$--$0.99$) throughout training, indicating that it classifies expert transitions correctly at all stages. In contrast, policy accuracy gradually decreases over time to $\approx 0.70-0.75 $, meaning that $\approx 25-30\%$ learner transitions are misclassified as expert by the end of  training. This indicates the expert demonstrations occupy a narrow, well-defined region of state space that the discriminator memorizes early on during training, while the learner generates transitions from a diverse region of the state-space, while partially overlapping with the expert demonstrations.

In contrast, PAIL and PAIL-PREF-D exhibits a different behavior where, alongside the decreasing policy accuracy, the expert accuracy also decreases significantly to $\approx 0.25$ towards the end of training. This behavior can be attributed to the preference-based reweighting mechanism. In PAIL, expert trajectories are weighted as per a probability distribution induced from the preference scores. 
As a result, the discriminator learns to distinguish policy behavior from  the highest-quality expert behaviors (as it is sampled more), rather than from the entire expert dataset; thus reducing the expert accuracy. We also notice PAIL-PREF-D reducing the expert accuracy further because of the additional regularization induced by the preference loss signal.\footnote{Discriminator Accuracy of other domains can be found in Table \ref{tab:final_discriminator_accuracy} of the appendix.}

\subsection{Ablation Studies}
In this section, we do several ablation studies to study the impact of different components on the preference aligned AIL framework.
\begin{table}[t]

\centering
\scriptsize
\captionsetup{skip=2pt}
\setlength{\tabcolsep}{3pt}
\renewcommand{\arraystretch}{0.9}
\caption{Final normalized return (mean $\pm$ std) across different teacher qualities for offline and online settings in Half Cheetah domain.}

\label{tab:teacher_quality_results}

\resizebox{\columnwidth}{!}{
\begin{tabular}{lcccccc}

\toprule

\textbf{Algorithm} 

& \textbf{Offline} & \textbf{Online} 

& \textbf{Offline} & \textbf{Online} 

& \textbf{Offline} & \textbf{Online} \\

\midrule
Teacher &

0.28 $\pm$ 0.05 &

0.28 $\pm$ 0.05 &

0.37 $\pm$ 0.18 &

0.37 $\pm$ 0.18 &

0.87 $\pm$ 0.01 &

0.87 $\pm$ 0.01 \\

PAIL-G &

0.47 $\pm$ 0.18 &

0.49 $\pm$ 0.19 &

0.43 $\pm$ 0.05 &

0.42 $\pm$ 0.18 &

-0.06 $\pm$ 0.01 &

-0.05 $\pm$ 0.01 \\

SAIL &

0.24 $\pm$ 0.02 &

0.24 $\pm$ 0.02 &

0.35 $\pm$ 0.10 &

0.35 $\pm$ 0.10 &

-0.06 $\pm$ 0.05 &

-0.06 $\pm$ 0.05 \\

SAIL-PREF-D &

0.46 $\pm$ 0.15 &

0.54 $\pm$ 0.04 &

0.58 $\pm$ 0.15 &

0.49 $\pm$ 0.11 &

-0.06 $\pm$ 0.01 &

-0.06 $\pm$ 0.01 \\

SAIL-PREF-Q &

0.25 $\pm$ 0.02 &

0.25 $\pm$ 0.03 &

0.36 $\pm$ 0.05 &

0.35 $\pm$ 0.05 &

-0.05 $\pm$ 0.04 &

-0.06 $\pm$ 0.01 \\

SAIL-TAC-D &

\textbf{0.62 $\pm$ 0.13} &

\textbf{0.76 $\pm$ 0.03} &

\textbf{0.67 $\pm$ 0.13} &

\textbf{0.65 $\pm$ 0.18} &

\textbf{-0.04 $\pm$ 0.50} &

\textbf{0.13 $\pm$ 0.60} \\

\bottomrule

\end{tabular}

}
\vspace{-2mm}
\end{table}

 \noindent \textbf{1. Different qualities of teacher.} 
 We did ablation across demonstration teachers of varying quality, with 
average normalized scores of $0.28$, $0.37$, and $0.87$ respectively, as summarized in Table~\ref{tab:teacher_quality_results} for Half-Cheetah. The  offline sub-optimal reward model is kept fixed. For sub-optimal teachers with normalized scores of $0.28$ and $0.37$, SAIL-PREF-D, SAIL-TAC-D and PAIL-G achieve a statistically significantly higher mean normalized return than vanilla SAIL ($p < 0.05$) demonstrating that the preference signals are effective especially when we have increased sub-optimal behavior. 
SAIL-TAC-D variant significantly outperforms SAIL-PREF-D ($p < 0.05$) for these sub-optimal teachers. This is attributed to the properties of the tanh activation used in the soft TAC loss. Soft-TAC can provide stronger gradients for preference comparisons near the decision boundary which is beneficial, while its saturating tanh function can suppresses gradients for large-margin disagreements between the sub-optimal prefrence teacher preference and that induced by the discriminator. For online variants, we observe similar results. 

However, as the teacher becomes optimal, (i.e., normalized score $0.87$), all of the algorithms including vanilla SAIL leads to policy collapse.
We hypothesize that this is due to two factors: (i) near-optimal teachers exhibit limited behavioral diversity, increasing the risk of overfitting, and (ii) the student rarely surpasses the teacher's return threshold, preventing demonstration augmentation. Therefore, the learned reward discourages deviations from expert behavior, limiting exploration and potentially leading to policy collapse\footnote{Results for other domains can be found in Table~\ref{tab:teacher_quality_all} of the Appendix.}.

\begin{table}[t]

\centering
\footnotesize
\captionsetup{skip=2pt}
\caption{Reward assignment functions used for different algorithms, where 
$d(s,a)=\log \frac{\rho_E(s,a)}{\rho_\pi(s,a)}$}

\label{tab:reward_functions}

\begin{tabular}{lc}

\toprule

\textbf{Divergence} & \textbf{Reward  Function} \\

\midrule

Forward KL~\cite{ghasemipour2020fairl} & $-d(s,a)\cdot e^{d(s,a)}$ \\

Backward KL~\cite{fu2018airl} & $d(s,a)$ \\

Jensen-Shanon (SAIL/PAIL)~\cite{ho2016generative} & $\log\!\left(1+\exp\!\big(d(s,a)\big)\right)$ \\

GAIL heuristic~\cite{orsini2021gailheuristic}  & $-\log\!\left(1+\exp\!\big(-d(s,a)\big)\right)$ \\

\bottomrule

\end{tabular}
\vspace{-8pt}
\end{table}

\noindent \textbf{2. Different types of reward functions in AIL.}
We tested different reward function each corresponding to a different divergence metric between the teacher and learner occupancy measure density studied in prior work~\cite{chirra2025discovering} as listed in Table~\ref{tab:reward_functions}. Table~\ref{tab:disc_reward_ablation_offline_online} lists the final mean normalized return of all the algorithm variants for different reward functions in Half Cheetah. As compared to other reward functional forms, the GAIL-JS has the best mean final normalized return as compared to the other reward functions on  50\% variants and Backward-KL performs better on the other 50\%. Results for other domains can be found in Table~\ref{tab:reward_ablation} of appendix where GAIL-JS exhibits best performance on Ant, Walker-2D and Reach domain.

\begin{table}[t]

\centering

\scriptsize

\caption{Comparison of different early stopping strategies for SAIL-PREF-D. Results are normalized scores. The \textbf{Vanilla SAIL} column corresponds to the original SAIL baseline without preference learning, while the remaining columns use SAIL-PREF-D with different early stopping thresholds. ``No stopping'' denotes training without early stopping.}

\label{tab:early_stopping}

\resizebox{\linewidth}{!}{

\begin{tabular}{lccccc}

\toprule

\textbf{Environment} & \textbf{Vanilla SAIL} & \textbf{100k} & \textbf{300k} & \textbf{500k} & \textbf{No Stopping} \\

\midrule

HalfCheetah (Offline) & 0.68 & 0.68 & 0.67 & 0.72 & \textbf{0.93} \\

HalfCheetah (Online)  & 0.68 & 0.70 & 0.72 & 0.77 & \textbf{0.90} \\

Ant (Offline)         & 0.25 & 0.28 & 0.34 & 0.43 & \textbf{0.56} \\

Ant (Online)          & 0.25 & 0.25 & 0.38 & 0.45 & \textbf{0.69} \\

Walker2d (Offline)    & 0.48 & 0.61 & 0.75 & 0.88 & \textbf{1.06} \\

Walker2d (Online)     & 0.48 & 0.63 & 0.77 & 0.92 & \textbf{0.99} \\

Swimmer (Offline)     & 0.49 & 0.53 & 0.65 & 0.68 & \textbf{0.77} \\

Swimmer (Online)      & 0.49 & 0.60 & 0.83 & 0.92 & \textbf{0.97} \\

Reach (Offline)      & 0.53 & 0.40 & 0.50 & 0.45 & \textbf{0.72} \\

Reach (Online)       & 0.53 & 0.45 & 0.53 & 0.50 & \textbf{0.83} \\

\bottomrule

\end{tabular}

}
\vspace{-6pt}
\end{table}

\noindent \textbf{3. Early Stopping in AIL.} We compare the effect of early stopping of preference supervision and report the results in Table~\ref{tab:early_stopping}. Specifically, we consider stopping preference supervision after 100k, 300k, and 500k environment steps, and compare these settings against our default configuration, which maintains preference supervision throughout training (denoted as No Stopping). We observe that continuous preference supervision consistently yields the best performance across most domains (4/5) except Reach, we observe a performance drop after preference supervision is removed, suggesting unlearning of the preference-guided behavior and resulting in a lower final normalized return under early stopping. Furthermore, both online and offline variants generally exhibit improved performance as the duration of preference supervision increases.

\begin{table}[t]
\centering
\captionsetup{skip=2pt}
\small
\caption{Final normalized return (mean $\pm$ std across seeds) under different discriminator reward assignment functions for HalfCheetah in the Offline and Online settings. GAIL-JS is the default reward function used in our method.}
\label{tab:disc_reward_ablation_offline_online}

\setlength{\tabcolsep}{2pt}
{\footnotesize
\resizebox{\columnwidth}{!}{%
\begin{tabular}{llcccc}
\toprule
\textbf{Method} & \textbf{Setting} &
\textbf{Backward-KL} &
\textbf{Forward-KL} &
\textbf{GAIL-H} &
\textbf{GAIL-JS (Ours)} \\
\midrule

\multirow{2}{*}{SAIL}
& Offline
& $\mathbf{0.73 \pm 0.05}$
& $-0.008 \pm 0.03$
& $0.69 \pm 0.20$
& $0.68 \pm 0.18$ \\
& Online
& $0.71 \pm 0.03$
& $-0.006 \pm 0.002$
& $\mathbf{0.72 \pm 0.04}$
& $0.68 \pm 0.18$ \\

\midrule

\multirow{2}{*}{SAIL-PREF-D}
& Offline
& $0.84 \pm 0.05$
& $-0.01 \pm 0.03$
& $0.80 \pm 0.01$
& $\mathbf{0.89 \pm 0.08}$ \\
& Online
& $0.73 \pm 0.15$
& $-0.015 \pm 0.003$
& $0.75 \pm 0.20$
& $\mathbf{0.90 \pm 0.15}$ \\

\midrule

\multirow{2}{*}{SAIL-TAC-D}
& Offline
& $\mathbf{0.93 \pm 0.05}$
& $0.08 \pm 0.04$
& $0.81 \pm 0.09$
& $0.91 \pm 0.05$ \\
& Online
& $0.89 \pm 0.05$
& $-0.055 \pm 0.20$
& $0.79 \pm 0.60$
& $\mathbf{0.91 \pm 0.17}$ \\

\midrule

\multirow{2}{*}{PAIL}
& Offline
& $0.78 \pm 0.02$
& $-0.02 \pm 0.04$
& $0.77 \pm 0.08$
& $\mathbf{0.81 \pm 0.18}$ \\
& Online
& $0.79 \pm 0.03$
& $-0.075 \pm 0.002$
& $0.75 \pm 0.02$
& $\mathbf{0.81 \pm 0.05}$ \\

\midrule

\multirow{2}{*}{PAIL-PREF-D}
& Offline
& $0.90 \pm 0.08$
& $0.005 \pm 0.009$
& $0.80 \pm 0.15$
& $\mathbf{0.90 \pm 0.11}$ \\
& Online
& $0.90 \pm 0.06$
& $-0.02 \pm 0.03$
& $0.78 \pm 0.30$
& $\mathbf{0.90 \pm 0.13}$ \\

\midrule

\multirow{2}{*}{PAIL-TAC-D}
& Offline
& $\mathbf{0.93 \pm 0.15}$
& $0.03 \pm 0.09$
& $0.69 \pm 0.10$
& $0.92 \pm 0.05$ \\
& Online
& $\mathbf{0.93 \pm 0.07}$
& $0.03 \pm 0.02$
& $0.84 \pm 0.07$
& $0.91 \pm 0.11$ \\

\bottomrule
\end{tabular}%
}
}
\vspace{-4mm}
\end{table}

\section{Conclusion}
In this work, we studied how to incorporate preference-based supervision into adversarial imitation learning when demonstrations are sub-optimal. We evaluated the integration of preference signals from a  preference-based reward model trained online or offline at three stages of the AIL pipeline: the data distribution, discriminator, and policy learning. Our empirical results across five challenging domains from Mujoco and Meta-World show that incorporating preferences at the discriminator level consistently provides the most benefit, improving stability and final performance compared to alternative integration points.  In contrast, incorporating preferences at the critic level provides little additional benefit, while data-level reweighting is generally beneficial while sometimes can introduce bias when the reward model is imperfect. We also show that the preference alignment loss is beneficial for other divergence metric inside AIL. For future work, we will look at the characteristic of the learned policy and reward model to see if they can be transferred for multi-task setting and would also want to incorporate preferences actively into the framework. 

\clearpage
\bibliographystyle{unsrt}
\bibliography{refs}
\clearpage
\appendix
\section{Appendix}

\subsection{Proof of Proposition}
\label{sec:proof}

\noindent\textbf{Proposition 1
(Sensitivity to Preference-Score Errors).}
Let $\mathcal{B}_T = \{\tau_i\}_{i=1}^{N}$ denote the
teacher buffer, and let $g_i = G_\phi(\tau_i)$ and
$g_i^* = G^*(\tau_i)$ represent the learned and
reference (optimal) trajectory scores, respectively.
Define the score estimation error as
$\delta_i = g_i - g_i^*$ and its range as
$\Delta_G = \max_i \delta_i - \min_i \delta_i$.
Let
$L_{\ell}(\psi) = \max_i \ell_i(\psi)
- \min_i \ell_i(\psi)$
denote the range of per-trajectory discriminator
losses, where
$\ell_i(\psi) =
\mathbb{E}_{(s,a)\sim\tau_i}
[-\log D_\psi(s,a)]$.

\noindent For $\beta > 0$, let $\mathcal{L}_D^W(\psi)$ and
$\mathcal{L}_D^*(\psi)$ denote the discriminator
loss functions obtained using softmax weights derived
from the learned and reference trajectory scores,
respectively, with the learner term held fixed.
Then,
\begin{equation*}
\label{eq:robustness_bound_appendix}
\left|
\mathcal{L}_D^W(\psi)
-
\mathcal{L}_D^*(\psi)
\right|
\leq
\frac{L_{\ell}(\psi)\,\Delta_G}{4\beta}.
\end{equation*}
\noindent 
\begin{proof}
Let $\delta_i = g_i - g_i^*$ denote the score
estimation error. We introduce interpolated scores
\begin{equation*}
g_i(t) = g_i^* + t\delta_i,
\quad t \in [0,1],
\end{equation*}
with corresponding softmax weights
\begin{equation*}
w_i(t) =
\frac{\exp(g_i(t)/\beta)}
{\sum_{j=1}^{N}\exp(g_j(t)/\beta)}.
\end{equation*}

\noindent Define the interpolated weighted discriminator loss
\begin{equation*}
F(t) = \sum_{i=1}^{N}w_i(t)\ell_i(\psi).
\end{equation*}
Since the learner term is identical in both
discriminator objectives, it cancels, giving
\begin{equation*}
\mathcal{L}_D^W(\psi)
-
\mathcal{L}_D^*(\psi)
= F(1)-F(0).
\end{equation*}

\noindent Differentiating $F(t)$ with respect to $t$ yields
\begin{align*}
F'(t)
&= \frac{1}{\beta}
\sum_{i=1}^{N}
\delta_i w_i(t)
\left(\ell_i(\psi)-F(t)\right)\\
&= \frac{1}{\beta}
\operatorname{Cov}_{w(t)}
\left(\delta,\ell(\psi)\right).
\end{align*}

By the Cauchy--Schwarz inequality,
\begin{align*}
|F'(t)|
&\leq \frac{1}{\beta}
\sqrt{
\operatorname{Var}_{w(t)}(\delta)
\operatorname{Var}_{w(t)}(\ell(\psi))
}.
\end{align*}

\noindent Since the variance of any bounded random variable
is at most one-fourth of its squared range,
\begin{align*}
\operatorname{Var}_{w(t)}(\delta)
&\leq \frac{\Delta_G^2}{4},\\
\operatorname{Var}_{w(t)}(\ell(\psi))
&\leq \frac{L_{\ell}^2(\psi)}{4}.
\end{align*}

Hence,
\begin{equation*}
|F'(t)|
\leq
\frac{L_{\ell}(\psi)\,\Delta_G}{4\beta}.
\end{equation*}

Applying the fundamental theorem of calculus,
\begin{align*}
|F(1)-F(0)|
&= \left|\int_0^1 F'(t)\,dt\right|\\
&\leq \int_0^1 |F'(t)|\,dt \text{ (by integral triangle inequality)}\\
&\leq \frac{L_{\ell}(\psi)\,\Delta_G}{4\beta}.
\end{align*}

Therefore,
\begin{equation*}
\left|
\mathcal{L}_D^W(\psi)
-
\mathcal{L}_D^*(\psi)
\right|
\leq
\frac{L_{\ell}(\psi)\,\Delta_G}{4\beta}
\end{equation*}
\end{proof}

\begin{table}[t]
\centering
\caption{Meta-World Push-v2: final normalized score (NS $=$ return$/4668.1$) at 1M steps, mean $\pm$ std over 5 seeds, when the SAIL-PREF-D preference loss is switched off at 100k, 300k or 500k environment steps, or kept throughout training.}
\label{tab:push_prefd_earlystop}
\footnotesize
\setlength{\tabcolsep}{4pt}
\begin{tabular}{@{}lcccc@{}}
\toprule
& \multicolumn{3}{c}{\textbf{PREF-D switched off at}} & \\
\cmidrule(lr){2-4}
\textbf{RM setting} & \textbf{100k} & \textbf{300k} & \textbf{500k} & \textbf{No stopping} \\
\midrule
Offline BPref & $0.22 \pm 0.07$ & $0.30 \pm 0.14$ & $0.26 \pm 0.08$ & \textbf{$0.35 \pm 0.11$} \\
Online RM     & $0.32 \pm 0.12$ & $0.26 \pm 0.13$ & $0.37 \pm 0.20$ & \textbf{$0.44 \pm 0.20$} \\
\bottomrule
\end{tabular}
\end{table}

\begin{table*}[t]
\centering
\small
\setlength{\tabcolsep}{3.5pt}
\renewcommand{\arraystretch}{0.95}

\caption{Final normalized return (mean $\pm$ approximate standard deviation) across different teacher qualities for offline and online settings in the Ant, Walker2d, Swimmer, and Reach domains. }
\label{tab:teacher_quality_all}

\newcommand{\best}[1]{\textcolor{blue}{\textbf{#1}}}

\begin{tabular}{llcccccc}
\toprule
\textbf{Environment}
& \textbf{Algorithm}
& \multicolumn{2}{c}{\textbf{Low Teacher}}
& \multicolumn{2}{c}{\textbf{Medium Teacher}}
& \multicolumn{2}{c}{\textbf{High Teacher}} \\
\cmidrule(lr){3-4}
\cmidrule(lr){5-6}
\cmidrule(lr){7-8}
&
& \textbf{Offline} & \textbf{Online}
& \textbf{Offline} & \textbf{Online}
& \textbf{Offline} & \textbf{Online} \\
\midrule

\multirow{6}{*}{\textbf{Ant}}
& Teacher
& 0.16  & 0.16 
& 0.19  & 0.19 
& 0.62  & 0.62  \\
& SAIL
& 0.10 $\pm$ 0.02 & 0.10 $\pm$ 0.03
& 0.17 $\pm$ 0.03 & 0.17 $\pm$ 0.04
& -0.16 $\pm$ 0.02 & -0.16 $\pm$ 0.03 \\
& PAIL-G
& \best{0.16 $\pm$ 0.03} & 0.14 $\pm$ 0.04
& 0.20 $\pm$ 0.05 & \best{0.20 $\pm$ 0.02}
& -0.13 $\pm$ 0.03 & \best{0.10 $\pm$ 0.05} \\
& SAIL-PREF-D
& 0.14 $\pm$ 0.04 & \best{0.15 $\pm$ 0.05}
& 0.21 $\pm$ 0.06 & 0.19 $\pm$ 0.05
& \best{-0.09 $\pm$ 0.03} & -0.11 $\pm$ 0.04 \\
& SAIL-TAC-D
& 0.10 $\pm$ 0.03 & 0.11 $\pm$ 0.05
& \best{0.24 $\pm$ 0.05} & 0.19 $\pm$ 0.04
& -0.13 $\pm$ 0.04 & -0.13 $\pm$ 0.05 \\
& SAIL-PREF-Q
& 0.11 $\pm$ 0.03 & 0.12 $\pm$ 0.04
& 0.15 $\pm$ 0.04 & 0.18 $\pm$ 0.05
& \best{-0.09 $\pm$ 0.03} & -0.10 $\pm$ 0.03 \\
\midrule

\multirow{6}{*}{\textbf{Walker2d}}
& Teacher & 0.10 & 0.10 & 0.58 & 0.58 & 1.08 & 1.08 \\
& SAIL
& 0.19 $\pm$ 0.03 & 0.19 $\pm$ 0.03
& 0.59 $\pm$ 0.05 & 0.59 $\pm$ 0.05
& 0.02 $\pm$ 0.02 & 0.01 $\pm$ 0.02 \\
& PAIL-G
& \best{0.68 $\pm$ 0.12} & \best{0.67 $\pm$ 0.15}
& 0.70 $\pm$ 0.10 & 0.68 $\pm$ 0.11
& 0.02 $\pm$ 0.02 & 0.02 $\pm$ 0.02 \\
& SAIL-PREF-D
& 0.57 $\pm$ 0.08 & 0.63 $\pm$ 0.07
& \best{0.72 $\pm$ 0.06} & \best{0.73 $\pm$ 0.07}
& \best{0.03 $\pm$ 0.02} & 0.01 $\pm$ 0.02 \\
& SAIL-TAC-D
& 0.51 $\pm$ 0.08 & 0.55 $\pm$ 0.08
& 0.61 $\pm$ 0.07 & 0.54 $\pm$ 0.07
& 0.01 $\pm$ 0.02 & 0.02 $\pm$ 0.02 \\
& SAIL-PREF-Q
& 0.29 $\pm$ 0.06 & 0.31 $\pm$ 0.09
& 0.55 $\pm$ 0.05 & 0.52 $\pm$ 0.05
& \best{0.03 $\pm$ 0.02} & \best{0.04 $\pm$ 0.02} \\
\midrule

\multirow{6}{*}{\textbf{Swimmer}}
& Teacher & 0.15 & 0.15 & 0.41 & 0.41 & 0.94 & 0.94 \\
& SAIL
& 0.21 $\pm$ 0.15 & 0.21 $\pm$ 0.15
& 0.39 $\pm$ 0.02 & 0.39 $\pm$ 0.02
& 0.93 $\pm$ 0.02 & 0.93 $\pm$ 0.02 \\
& PAIL-G
& 0.38 $\pm$ 0.20 & 0.35 $\pm$ 0.25
& \best{0.61 $\pm$ 0.10} & \best{0.51 $\pm$ 0.15}
& \best{0.98 $\pm$ 0.03} & \best{0.95 $\pm$ 0.01} \\
& SAIL-PREF-D
& \best{0.39 $\pm$ 0.30} & \best{0.50 $\pm$ 0.12}
& 0.48 $\pm$ 0.25 & 0.39 $\pm$ 0.12
& 0.93 $\pm$ 0.01 & 0.93 $\pm$ 0.03 \\
& SAIL-TAC-D
& 0.34 $\pm$ 0.35 & 0.29 $\pm$ 0.30
& 0.51 $\pm$ 0.10 & 0.38 $\pm$ 0.10
& 0.94 $\pm$ 0.03 & 0.92 $\pm$ 0.03 \\
& SAIL-PREF-Q
& 0.31 $\pm$ 0.30 & 0.37 $\pm$ 0.25
& 0.43 $\pm$ 0.21 & 0.36 $\pm$ 0.04
& 0.92 $\pm$ 0.03 & 0.91 $\pm$ 0.05 \\
\midrule

\multirow{6}{*}{\textbf{Reach}}
& Teacher & 0.15 & 0.15 & 0.20 & 0.20 & 0.98 & 0.98 \\
& SAIL
& 0.40 $\pm$ 0.05 & 0.40 $\pm$ 0.05
& 0.52 $\pm$ 0.05 & 0.52 $\pm$ 0.05
& 0.34 $\pm$ 0.05 & 0.34 $\pm$ 0.05 \\
& PAIL-G
& 0.43 $\pm$ 0.17 & 0.52 $\pm$ 0.03
& 0.53 $\pm$ 0.15 & 0.49 $\pm$ 0.03
& 0.49 $\pm$ 0.20 & 0.39 $\pm$ 0.25 \\
& SAIL-PREF-D
& \best{0.61 $\pm$ 0.10} & \best{0.65 $\pm$ 0.07}
& \best{0.61 $\pm$ 0.15} & 0.63 $\pm$ 0.07
& \best{0.68 $\pm$ 0.16} & \best{0.55 $\pm$ 0.14} \\
& SAIL-TAC-D
& 0.50 $\pm$ 0.06 & 0.55 $\pm$ 0.07
& 0.56 $\pm$ 0.08 & \best{0.64 $\pm$ 0.05}
& 0.46 $\pm$ 0.25 & 0.51 $\pm$ 0.05 \\
& SAIL-PREF-Q
& 0.47 $\pm$ 0.03 & 0.49 $\pm$ 0.01
& 0.41 $\pm$ 0.35 & 0.50 $\pm$ 0.15
& 0.34 $\pm$ 0.08 & 0.35 $\pm$ 0.07 \\
\midrule
\multirow{6}{*}{\textbf{Push}}
& Teacher
& 0.10  & 0.10 
& 0.31  & 0.31 
& 0.94  & 0.94  \\
& SAIL
& 0.03 $\pm$ 0.01 & 0.03 $\pm$ 0.01
& 0.12 $\pm$ 0.04 & 0.12 $\pm$ 0.04
& 0.67 $\pm$ 0.14 & 0.67 $\pm$ 0.14 \\
& PAIL-G
& 0.05 $\pm$ 0.01 & \best{0.07 $\pm$ 0.03}
& \best{0.22 $\pm$ 0.02} & \best{0.37 $\pm$ 0.17}
& \best{0.86 $\pm$ 0.08} & 0.75 $\pm$ 0.08 \\
& SAIL-PREF-D
& 0.04 $\pm$ 0.02 & 0.04 $\pm$ 0.03
& 0.10 $\pm$ 0.07 & 0.17 $\pm$ 0.27
& 0.70 $\pm$ 0.10 & 0.74 $\pm$ 0.07 \\
& SAIL-TAC-D
& \best{0.05 $\pm$ 0.01} & 0.05 $\pm$ 0.02
& 0.02 $\pm$ 0.01 & 0.08 $\pm$ 0.09
& 0.73 $\pm$ 0.14 & \best{0.80 $\pm$ 0.16} \\
& SAIL-PREF-Q
& 0.03 $\pm$ 0.01 & 0.03 $\pm$ 0.01
& 0.10 $\pm$ 0.05 & 0.14 $\pm$ 0.11
& 0.82 $\pm$ 0.06 & 0.67 $\pm$ 0.17 \\

\bottomrule
\end{tabular}
\end{table*}

\begin{table*}[t]
\centering
\newcommand{\bestm}[1]{\textcolor{blue}{\mathbf{#1}}}
\caption{
Final normalized return (mean $\pm$ standard deviation across seeds) under different discriminator reward assignment functions for all domains with a pretrained (trained offline)  reward model. GAIL-JS corresponds to the default reward used in our method.
}
\label{tab:reward_ablation}
\resizebox{\textwidth}{!}{%
\begin{tabular}{llcccc}
\toprule
\textbf{Environment} & \textbf{Method} & \textbf{Backward-KL (AIRL)} & \textbf{Forward-KL (FAIRL)} & \textbf{GAIL-H} & \textbf{GAIL-JS (Ours)} \\
\midrule
\multirow{6}{*}{HalfCheetah}
& SAIL        & $\bestm{0.73 \pm 0.05}$ & $-0.008 \pm 0.03$ & $0.69 \pm 0.20$ & $0.68 \pm 0.18$ \\
& SAIL-PREF-D & $0.84 \pm 0.05$ & $-0.01 \pm 0.03$  & $0.80 \pm 0.01$ & $\bestm{0.89 \pm 0.08}$ \\
& SAIL-TAC-D  & $\bestm{0.93 \pm 0.05}$ & $0.08 \pm 0.04$   & $0.81 \pm 0.09$ & $0.91 \pm 0.05$ \\
& PAIL        & $0.78 \pm 0.02$ & $-0.02 \pm 0.04$  & $0.77 \pm 0.08$ & $\bestm{0.81 \pm 0.18}$ \\
& PAIL-PREF-D & $0.90 \pm 0.08$ & $0.005 \pm 0.009$ & $0.80 \pm 0.15$ & $\bestm{0.90 \pm 0.11}$ \\
& PAIL-TAC-D  & $\bestm{0.93 \pm 0.15}$ & $0.03 \pm 0.09$   & $0.69 \pm 0.10$ & $0.92 \pm 0.05$ \\
\midrule
\multirow{6}{*}{Ant}
& SAIL        & $-0.0010 \pm 0.00004$ & $0.188 \pm 0.04$  & $-0.0013$ & $\bestm{0.27 \pm 0.05}$ \\
& SAIL-PREF-D & $-0.0010 \pm 0.00001$ & $0.298 \pm 0.01$  & $-0.0003$ & $\bestm{0.56 \pm 0.04}$ \\
& SAIL-TAC-D  & $-0.0020 \pm 0.0001$  & $-0.27 \pm 0.02$  & $-0.0020$ & $\bestm{0.70 \pm 0.02}$ \\
& PAIL        & $-0.0010 \pm 0.00001$ & $-0.23 \pm 0.001$ & $-0.0004$ & $\bestm{0.51 \pm 0.07}$ \\
& PAIL-PREF-D & $-0.0010 \pm 0.00002$ & $-0.25 \pm 0.02$  & $-0.0014$ & $\bestm{0.62 \pm 0.05}$ \\
& PAIL-TAC-D  & $-0.0010 \pm 0.00001$ & $-0.27 \pm 0.03$  & $-0.0016$ & $\bestm{0.69 \pm 0.03}$ \\
\midrule

\multirow{6}{*}{Walker2d}
& SAIL        & $-0.0007 \pm 0.000001$ & $0.122 \pm 0.09$ & $-0.0011 \pm 0.0003$ & $\bestm{0.48 \pm 0.15}$ \\
& SAIL-PREF-D & $-0.00094 \pm 0.00001$ & $0.18 \pm 0.02$  & $-0.0010 \pm 0.0003$ & $\bestm{0.99 \pm 0.05}$ \\
& SAIL-TAC-D  & $-0.0012 \pm 0.0001$   & $0.17 \pm 0.05$  & $-0.0011 \pm 0.0005$ & $\bestm{0.74 \pm 0.18}$ \\
& PAIL        & $-0.0016 \pm 0.0001$   & $0.21 \pm 0.03$  & $-0.0009 \pm 0.0001$ & $\bestm{0.93 \pm 0.04}$ \\
& PAIL-PREF-D & $-0.0012 \pm 0.0002$   & $0.21 \pm 0.08$  & $-0.0009 \pm 0.0003$ & $\bestm{1.07 \pm 0.02}$ \\
& PAIL-TAC-D  & $-0.0011 \pm 0.00001$  & $0.30 \pm 0.05$  & $-0.0008 \pm 0.0001$ & $\bestm{0.97 \pm 0.08}$ \\
\midrule

\multirow{6}{*}{Swimmer}
& SAIL        & $0.47 \pm 0.17$ & $-0.016 \pm 0.03$ & $\bestm{0.54 \pm 0.15}$ & $0.54 \pm 0.07$ \\
& SAIL-PREF-D & $0.54 \pm 0.15$ & $0.045 \pm 0.02$  & $\bestm{0.80 \pm 0.05}$ & $0.77 \pm 0.05$ \\
& SAIL-TAC-D  & $0.66 \pm 0.13$ & $0.027 \pm 0.04$  & $\bestm{0.74 \pm 0.11}$ & $0.72 \pm 0.07$ \\
& PAIL        & $0.67 \pm 0.15$ & $0.018 \pm 0.005$ & $\bestm{0.79 \pm 0.08}$ & $0.75 \pm 0.06$ \\
& PAIL-PREF-D & $0.68 \pm 0.13$ & $0.02 \pm 0.05$   & $0.79 \pm 0.10$ & $\bestm{0.82 \pm 0.09}$ \\
& PAIL-TAC-D  & $0.88 \pm 0.05$ & $-0.001 \pm 0.01$ & $\bestm{0.98 \pm 0.01}$ & $0.91 \pm 0.08$ \\
\midrule

\multirow{6}{*}{Reach}
& SAIL        & $0.451 \pm 0.215$ & $0.176 \pm 0.098$ & $0.534 \pm 0.074$ & $\bestm{0.53 \pm 0.25}$ \\
& SAIL-PREF-D & $0.721 \pm 0.071$ & $0.101 \pm 0.053$ & $0.709 \pm 0.099$ & $\bestm{0.72 \pm 0.27}$ \\
& SAIL-TAC-D  & $0.487 \pm 0.270$ & $0.051 \pm 0.063$ & $0.567 \pm 0.090$ & $\bestm{0.67 \pm 0.15}$ \\
& PAIL        & $0.316 \pm 0.230$ & $0.142 \pm 0.256$ & $0.432 \pm 0.122$ & $\bestm{0.47 \pm 0.12}$ \\
& PAIL-PREF-D & $0.583 \pm 0.108$ & $0.156 \pm 0.134$ & $\bestm{0.666 \pm 0.085}$ & $0.60 \pm 0.09$ \\
& PAIL-TAC-D  & $0.376 \pm 0.309$ & $0.141 \pm 0.169$ & $0.525 \pm 0.268$ & $\bestm{0.61 \pm 0.15}$ \\

\midrule
\multirow{6}{*}{Push}
& SAIL        & $0.037 \pm 0.037$ & $0.0031 \pm 0.0016$ & $0.019 \pm 0.0082$ & $\bestm{0.241 \pm 0.058}$ \\
& SAIL-PREF-D & $0.024 \pm 0.010$ & $0.0035 \pm 0.0015$ & $0.039 \pm 0.039$ & $\bestm{0.348 \pm 0.110}$ \\
& SAIL-TAC-D  & $0.022 \pm 0.0035$ & $0.0017 \pm 0.0013$ & $0.017 \pm 0.0045$ & $\bestm{0.461 \pm 0.231}$ \\
& PAIL        & $0.019 \pm 0.0059$ & $0.0070 \pm 0.0031$ & $0.014 \pm 0.0030$ & $\bestm{0.240 \pm 0.246}$ \\
& PAIL-PREF-D & $0.019 \pm 0.0047$ & $0.015 \pm 0.024$ & $0.020 \pm 0.0057$ & $\bestm{0.293 \pm 0.224}$ \\
& PAIL-TAC-D  & $0.016 \pm 0.0040$ & $0.0043 \pm 0.0044$ & $0.016 \pm 0.0052$ & $\bestm{0.125 \pm 0.026}$ \\
\bottomrule
\end{tabular}%
}
\end{table*}

\begin{table*}[t]
\centering
\newcommand{\bestm}[1]{\textcolor{blue}{\mathbf{#1}}}
\caption{
Final normalized return (mean $\pm$ standard deviation across seeds) under different discriminator reward assignment functions for all domains with an online reward model. GAIL-JS corresponds to the default reward used in our method. 
}
\label{tab:reward_ablation_online}
\resizebox{\textwidth}{!}{%
\begin{tabular}{llcccc}
\toprule
\textbf{Environment} & \textbf{Method} & \textbf{Backward-KL (AIRL)} & \textbf{Forward-KL (FAIRL)} & \textbf{GAIL-H} & \textbf{GAIL-JS (Ours)} \\
\midrule
\multirow{6}{*}{HalfCheetah}
& SAIL        & $0.71 \pm 0.03$ & $-0.006 \pm 0.002$ & $\bestm{0.72 \pm 0.04}$ & $0.68 \pm 0.18$ \\
& SAIL-PREF-D & $0.73 \pm 0.15$ & $-0.015 \pm 0.003$ & $0.75 \pm 0.20$ & $\bestm{0.90 \pm 0.15}$ \\
& SAIL-TAC-D  & $0.89 \pm 0.05$ & $-0.055 \pm 0.20$  & $0.79 \pm 0.60$ & $\bestm{0.91 \pm 0.17}$ \\
& PAIL        & $0.79 \pm 0.03$ & $-0.075 \pm 0.002$ & $0.75 \pm 0.02$ & $\bestm{0.81 \pm 0.05}$ \\
& PAIL-PREF-D & $0.90 \pm 0.06$ & $-0.02 \pm 0.03$   & $0.78 \pm 0.30$ & $\bestm{0.90 \pm 0.13}$ \\
& PAIL-TAC-D  & $\bestm{0.93 \pm 0.07}$ & $0.03 \pm 0.02$    & $0.84 \pm 0.07$ & $0.91 \pm 0.11$ \\
\midrule

\multirow{6}{*}{Ant}
& SAIL        & $-0.0011 \pm 0.00074$ & $-0.188 \pm 0.074$ & $-0.0011 \pm 0.00053$ & $\bestm{0.254 \pm 0.112}$ \\
& SAIL-PREF-D & $-0.0018 \pm 0.00044$ & $-0.260 \pm 0.033$ & $-0.0018 \pm 0.00026$ & $\bestm{0.616 \pm 0.043} $ \\
& SAIL-TAC-D  & $-0.0016 \pm 0.00046$ & $-0.282 \pm 0.084$ & $-0.0015 \pm 0.00030$ & $\bestm{0.584 \pm 0.132} $ \\
& PAIL        & $-0.0015 \pm 0.00078$ & $-0.256 \pm 0.060$ & $-0.00048 \pm 0.00038$ & $\bestm{0.501 \pm 0.075} $ \\
& PAIL-PREF-D & $-0.0021 \pm 0.00039$ & $-0.332 \pm 0.047$ & $-0.0019 \pm 0.00027$ & $\bestm{0.698 \pm 0.119}$ \\
& PAIL-TAC-D  & $-0.0019 \pm 0.00052$ & $-0.297 \pm 0.053$ & $-0.0015 \pm 0.00048$ & $\bestm{0.617 \pm 0.079} $ \\
\midrule
\multirow{6}{*}{Walker2d}
& SAIL        & $0.041 \pm 0.094$ & $0.123 \pm 0.103$ & $-0.0012 \pm 0.000081$ & $\bestm{0.398 \pm 0.084} $ \\
& SAIL-PREF-D & $0.145 \pm 0.327$ & $0.117 \pm 0.067$ & $-0.0016 \pm 0.0043$ & $\bestm{1.023 \pm 0.060} $ \\
& SAIL-TAC-D  & $-0.00060 \pm 0.00079$ & $0.131 \pm 0.082$ & $0.011 \pm 0.016$ & $\bestm{0.848 \pm 0.130} $ \\
& PAIL        & $0.056 \pm 0.090$ & $0.205 \pm 0.023$ & $0.0049 \pm 0.013$ & $\bestm{0.466 \pm 0.422}$ \\
& PAIL-PREF-D & $0.030 \pm 0.069$ & $0.182 \pm 0.104$ & $0.011 \pm 0.022$ & $\bestm{0.949 \pm 0.185} $ \\
& PAIL-TAC-D  & $0.0077 \pm 0.019$ & $0.203 \pm 0.107$ & $-0.00085 \pm 0.000035$ & $\bestm{1.062 \pm 0.058} $ \\
\midrule
\multirow{6}{*}{Swimmer}
& SAIL        & $0.470 \pm 0.075$ & $-0.016 \pm 0.044$ & $\bestm{0.541 \pm 0.153}$ & $0.537 \pm 0.046 $ \\
& SAIL-PREF-D & $0.896 \pm 0.093$ & $-0.037 \pm 0.028$ & $0.855 \pm 0.247$ & $\bestm{0.969 \pm 0.025} $ \\
& SAIL-TAC-D  & $0.570 \pm 0.121$ & $0.011 \pm 0.027$ & $0.637 \pm 0.067$ & $\bestm{0.733 \pm 0.113} $ \\
& PAIL        & $0.663 \pm 0.412$ & $-0.0027 \pm 0.031$ & $\bestm{0.948 \pm 0.022}$ & $0.851 \pm 0.101 $ \\
& PAIL-PREF-D & $0.734 \pm 0.450$ & $0.0063 \pm 0.058$ & $0.943 \pm 0.115 $ & $\bestm{0.991 \pm 0.014}$ \\
& PAIL-TAC-D  & $0.948 \pm 0.106$ & $0.024 \pm 0.017$ & $\bestm{1.000 \pm 0.0066}$ & $0.941 \pm 0.079$ \\
\midrule
\multirow{6}{*}{Reach}
& SAIL        & $0.451 \pm 0.215$ & $0.176 \pm 0.098$ & $\bestm{0.534 \pm 0.074}$ & $0.374 \pm 0.290$ \\
& SAIL-PREF-D & $0.554 \pm 0.473$ & $0.061 \pm 0.051$ & $\bestm{0.843 \pm 0.082}$ & $0.565 \pm 0.464$ \\
& SAIL-TAC-D  & $\bestm{0.697 \pm 0.034}$ & $0.051 \pm 0.031$ & $0.527 \pm 0.221$ & $0.398 \pm 0.357$ \\
& PAIL        & $0.432 \pm 0.217$ & $0.107 \pm 0.187$ & $\bestm{0.527 \pm 0.064}$ & $0.488 \pm 0.095$ \\
& PAIL-PREF-D & $\bestm{0.727 \pm 0.382}$ & $0.260 \pm 0.132$ & $0.692 \pm 0.354$ & $0.614 \pm 0.364$ \\
& PAIL-TAC-D  & $0.567 \pm 0.333$ & $0.049 \pm 0.036$ & $\bestm{0.743 \pm 0.066}$ & $0.563 \pm 0.207$ \\

\midrule
\multirow{6}{*}{Push}
& SAIL        & $0.037 \pm 0.037$ & $0.0031 \pm 0.0016$ & $0.019 \pm 0.0082$ & $\bestm{0.241 \pm 0.058}$ \\
& SAIL-PREF-D & $0.023 \pm 0.0064$ & $0.0040 \pm 0.0036$ & $0.018 \pm 0.0071$ & $\bestm{0.438 \pm 0.197}$ \\
& SAIL-TAC-D  & $0.031 \pm 0.029$ & $0.0020 \pm 0.0012$ & $0.024 \pm 0.0084$ & $\bestm{0.318 \pm 0.141}$ \\
& PAIL        & $0.022 \pm 0.014$ & $0.0076 \pm 0.0066$ & $0.012 \pm 0.0057$ & $\bestm{0.758 \pm 0.082}$ \\
& PAIL-PREF-D & $0.012 \pm 0.0050$ & $0.0096 \pm 0.0072$ & $0.016 \pm 0.013$ & $\bestm{0.748 \pm 0.108}$ \\
& PAIL-TAC-D  & $0.022 \pm 0.0063$ & $0.014 \pm 0.0084$ & $0.030 \pm 0.022$ & $\bestm{0.689 \pm 0.183}$ \\
\bottomrule
\end{tabular}%
 }
\end{table*}

\begin{table*}[t]
\centering
\caption{Meta-World Reach-v2 and Push-v2 held-out success rates (\%, mean $\pm$ std)
under offline pretrained and online reward-model (RM) settings. Push-v2 is evaluated
at $10^6$ environment steps over 5 seeds with 50 fixed held-out goals and reports
ever-success (reaching the goal at any point in the episode).
\textbf{Bold} marks the best method in each environment and RM setting.}
\label{tab:metaworld_success_rate}
\small
\setlength{\tabcolsep}{6pt}
\renewcommand{\arraystretch}{1.1}
\begin{tabular}{@{}l
                r@{\,$\pm$\,}l r@{\,$\pm$\,}l
                r@{\,$\pm$\,}l r@{\,$\pm$\,}l@{}}
\toprule
& \multicolumn{4}{c}{\textbf{Reach-v2}} & \multicolumn{4}{c}{\textbf{Push-v2}} \\
\cmidrule(lr){2-5}\cmidrule(l){6-9}
\textbf{Method}
& \multicolumn{2}{c}{\textbf{Offline RM}} & \multicolumn{2}{c}{\textbf{Online RM}}
& \multicolumn{2}{c}{\textbf{Offline RM}} & \multicolumn{2}{c}{\textbf{Online RM}} \\
\midrule

SAIL          & 18.0 & 11.0 &  18.0 & 11.0 & 50.0 & 21.2 & 50.0 & 21.2 \\
SAIL-PREF-D

& \textbf{51.0} & \textbf{27.0}

& \textbf{52.0} & \textbf{39.0}

& \textbf{66.0} & \textbf{11.3}

& 60.0 & 10.4 \\

SAIL-TAC-D

& 30.0 & 24.0

& 29.0 & 27.0

& 64.0 & 11.3

& 55.0 & 9.9 \\

SAIL-PREF-Q

& 21.0 & 10.0

& 16.0 & 9.0

& 54.0 & 11.3

& 57.0 & 1.4 \\

PAIL-GT       & 20.0 & 13.0 & 17.0 &  6.0 & \textbf{60.8} & \textbf{14.6} & 79.0 & 7.5 \\
\midrule
PAIL-RM       & 14.0 & 12.0 & 22.0 & 14.0 & 17.2 & 22.8 & 70.2 & 20.2 \\
PAIL-PREF-D

& \textbf{32.0} & \textbf{15.0}

& \textbf{55.0} & \textbf{44.0}

& \textbf{48.0} & \textbf{5.7}

& \textbf{79.0} & \textbf{9.9} \\

PAIL-TAC-D

& 22.0 & 18.0

& 37.0 & 21.0

& 33.0 & 26.9

& 73.0 & 1.4 \\
PAIL-PREF-Q   & 24.0 & 12.0 & 26.0 & 13.0 & 20.8 & 19.8 & 69.4 & 13.2 \\
\bottomrule
\end{tabular}
\end{table*}

\subsection{Experiment Details}

We conduct experiments on four MuJoCo tasks (HalfCheetah, Walker2d, Ant and
Swimmer) and two Meta-World MT1 tasks (Reach-v2 and Push-v2). The Reach-v2
environment, SAC teacher and offline reward model are described in
Table~\ref{tab:reach-setup}. The Push-v2 environment, TQC teacher,
demonstrations (including the checkpoints used in the teacher-quality
ablation) and both reward models are given in Table~\ref{tab:push-teacher-data}.
The MuJoCo and Reach-v2 experiments use TD3 as the underlying RL algorithm
(Table~\ref{tab:appendix_td3_hyperparams}) with a state--action discriminator
(Table~\ref{tab:appendix_discriminator_settings}). On Push-v2, TD3 did not
learn successfully, so we use TQC~\citep{kuznetsov2020controlling}, whose
discriminator reads the critic's state features; the network architecture and
settings are listed in Table~\ref{tab:push-networks}.\\
\noindent \textbf{Reward models.}
In the offline setting, a preference-based reward model is pretrained with
PEBBLE (Table~\ref{tab:pebble-rm} for MuJoCo and Reach-v2, and
Table~\ref{tab:push-teacher-data} for Push-v2). In the online setting, a reward
model is trained inside the AIL framework every 1{,}000 environment steps; its
settings are in Table~\ref{tab:appendix_online_rm_settings}, and the Push-v2
version is in Table~\ref{tab:push-teacher-data}.\\
\noindent \textbf{Other hyper-parameters.}
Table~\ref{tab:pref-coeffs} lists the preference-loss coefficients for each
environment, and Table~\ref{tab:pref_beta} the PAIL temperatures. On Push-v2,
PREF-D, PREF-Q and TAC-D needed scaling changes;
Tables~\ref{tab:push-prefd}, \ref{tab:push-qpref} and \ref{tab:push-tacd}
compare the original and Push-v2 settings.\\

\noindent \textbf{Evaluation metric- Normalized score.}
For all environments, we report the normalized score as the mean evaluation return of the learned policy relative to the expert reference return:
\begin{equation*}
\mathrm{NS}
=
\frac{\frac{1}{N}\sum_{i=1}^{N} R_i}
{R_{\mathrm{expert}}},
\end{equation*}
where $R_i$ denotes the return of the learned policy in evaluation episode $i$, $N$ is the number of evaluation episodes, and $R_{\mathrm{expert}}$ is the fixed reference return obtained from the expert policy.

\begin{table}[t]
\centering
 \captionsetup{skip=2pt}
\caption{Demonstrator and reward-teacher detail of Meta-World environment Push. \textbf{RM Ret.} refers to the mean normalized return (NR) of the pretrained reward model; \textbf{Demo Ret} denotes the mean NR of demo teacher and \textbf{Demo Oracle} denotes the mean NR of an optimal TQC agent for Meta-World Push trained using ground-truth reward.}
\label{tab:suboptimality_push}
\setlength{\tabcolsep}{4pt}
\small
\begin{tabular}{lcccccc}
\toprule
\textbf{Env} & \textbf{\# Demo} & \textbf{RM Ret. }  & \textbf{RM Oracle} & \textbf{Demo Ret} & \textbf{Demo Oracle} \\
\midrule
Push-v2    &50 & 0.83 & 0.99 & 0.54  & 1 \\
\bottomrule
\end{tabular}%

\vspace{-4mm}
\end{table}

\begin{figure*}[t]
\centering
\includegraphics[width=\textwidth]{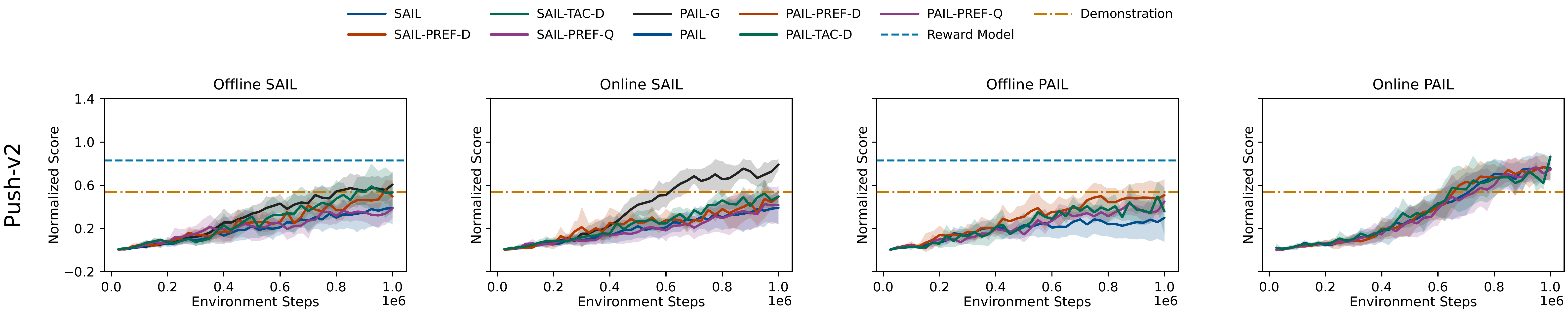}
\caption{Normalized average return of offline and online SAIL and PAIL based  algorithms  Meta-World environment Push-v2. Preference-guided variants consistently outperform their corresponding baselines across most settings. Dashed blue and orange lines denote the reward model and demonstrator performance, respectively.}
\label{fig:sail_push_env}
\vspace{-15pt}
\end{figure*}

\subsection{Ablation study:}
\noindent \textbf{1. Effect of teacher quality.} The policy collapse with near optimal teacher in Ant, Walker2d, and HalfCheetah unlike Swimmer and Meta-World Reach and Push is shown in Table~\ref{tab:teacher_quality_all}. The SAIL and PAIL variants which does not learn from an optimal teacher (denoted as High Teacher) consistently exhibit near-perfect discrimination of policy samples ($\mathrm{Acc}_{\pi}\geq0.99$) and nearly constant imitation rewards, consistent with weakly overlapping teacher and learner distributions providing poor adversarial learning signals~\cite{arjovsky2017towards,peng2018variational}. This mismatch also never triggers SAIL’s adaptive mechanism. Walker2d and Ant show an additional failure mode: early termination coincides with extremely large critic estimates and HalfCheetah collapses even without termination. 
In Swimmer and Reach, the learner also reaches teacher-like states early, through periodic joint motion and direct end-effector movement toward the goal. In Push, the arm's approach to the puck partially overlaps with the teacher's early states.

Across all domains and varying teacher qualities, preference-augmented variants at all three levels consistently outperform SAIL, with particularly strong performance at the discriminator and data levels. Furthermore, \textit{the best preference augmented version outperforms the medium expertise teacher's performance across all domains and majority of domains (3/5) for low expertise teacher}.\\

\noindent \textbf{2. Effect of different reward functions.} 
Table~\ref{tab:reward_ablation} and \ref{tab:reward_ablation_online} reports the final normalized returns across all reward models (trained offline and online) and domains. As can be seen, the GAIL-JS reward  used in our learning framework outperforms all the other reward functions for Ant, Walker2d and Push across all algorithms and reward function training mode (online and offline). For Swimmer and Reach domains, the GAIL-H reward function achieves better normalized return than GAIL-JS $(p < 0.05 )$ for few algorithm variants. Backward KL reward function also emerges as the winner in terms of performance for some variants in Half-Cheetah. 

Overall, GAIL-JS performs better than other reward functions across all the algorithm variants. \textit{Preference
supervision in the discriminator level helps across different reward functions, wherever the base
adversarial reward provides a usable learning signal.}\\

\noindent \textbf{3. Effect of early stopping.} For the additional Push domain, as shown in Table~\ref{tab:push_prefd_earlystop}, continuous preference supervision throughout training achieves higher final normalized returns than early stopping, under both offline and online reward-model settings as consistent with other domains.

\begin{table*}[t]
\centering
\caption{Final discriminator accuracy ($\text{mean} \pm \text{std}$) on expert and policy samples across five continuous-control environments under offline and online reward-model (RM) settings. Results are evaluated at the final training step ($\approx 10^6$ environment steps) across independent seeds. }
\label{tab:final_discriminator_accuracy}
\small
\setlength{\tabcolsep}{5pt}
\renewcommand{\arraystretch}{1.05}
\begin{tabular}{@{}llcccc@{}}
\toprule
\multirow{2}{*}{\textbf{Environment}} & \multirow{2}{*}{\textbf{Algorithm}} & \multicolumn{2}{c}{\textbf{Offline RM}} & \multicolumn{2}{c}{\textbf{Online RM}} \\
\cmidrule(lr){3-4}\cmidrule(lr){5-6}
& & \textbf{Expert Acc.} & \textbf{Policy Acc.} & \textbf{Expert Acc.} & \textbf{Policy Acc.} \\
\midrule
\multirow{4}{*}{Ant}
& SAIL        & $0.9813 \pm 0.0148$ & $0.7824 \pm 0.1065$ & $0.9813 \pm 0.0148$ & $0.7824 \pm 0.1065$ \\
& SAIL-PREF-D & $0.9344 \pm 0.0240$ & $0.6583 \pm 0.0388$ & $0.9403 \pm 0.0244$ & $0.7604 \pm 0.0479$ \\
& PAIL        & $0.2573 \pm 0.1012$ & $0.6560 \pm 0.0857$ & $0.1284 \pm 0.0408$ & $0.7485 \pm 0.0747$ \\
& PAIL-PREF-D & $0.2660 \pm 0.0480$ & $0.6095 \pm 0.0380$ & $0.2543 \pm 0.1204$ & $0.7125 \pm 0.1033$ \\
\midrule
\multirow{4}{*}{Swimmer}
& SAIL        & $0.9138 \pm 0.0686$ & $0.3180 \pm 0.0362$ & $0.9138 \pm 0.0686$ & $0.3180 \pm 0.0362$ \\
& SAIL-PREF-D & $0.9157 \pm 0.0629$ & $0.3999 \pm 0.1481$ & $0.8881 \pm 0.1153$ & $0.4832 \pm 0.0498$ \\
& PAIL        & $0.6084 \pm 0.2409$ & $0.3661 \pm 0.1559$ & $0.3777 \pm 0.0699$ & $0.4432 \pm 0.1122$ \\
& PAIL-PREF-D & $0.3847 \pm 0.0721$ & $0.4133 \pm 0.0481$ & $0.5669 \pm 0.1110$ & $0.4176 \pm 0.0833$ \\
\midrule
\multirow{4}{*}{Walker2d}
& SAIL        & $0.9838 \pm 0.0167$ & $0.8270 \pm 0.0836$ & $0.9838 \pm 0.0167$ & $0.8270 \pm 0.0836$ \\
& SAIL-PREF-D & $0.9194 \pm 0.0683$ & $0.7487 \pm 0.1023$ & $0.9162 \pm 0.0265$ & $0.7843 \pm 0.0330$ \\
& PAIL        & $0.2073 \pm 0.0274$ & $0.7069 \pm 0.0427$ & $0.3725 \pm 0.3894$ & $0.8475 \pm 0.1007$ \\
& PAIL-PREF-D & $0.2617 \pm 0.0894$ & $0.7166 \pm 0.0875$ & $0.1314 \pm 0.0450$ & $0.8392 \pm 0.0653$ \\
\midrule
\multirow{4}{*}{Reach-v2}
& SAIL        & $1.0000 \pm 0.0000$ & $0.9482 \pm 0.0173$ & $1.0000 \pm 0.0000$ & $0.9482 \pm 0.0173$ \\
& SAIL-PREF-D & $0.9850 \pm 0.0136$ & $0.8344 \pm 0.1032$ & $0.9698 \pm 0.0342$ & $0.8499 \pm 0.0848$ \\
& PAIL        & $0.1302 \pm 0.0370$ & $0.9697 \pm 0.0168$ & $0.1914 \pm 0.0624$ & $0.9717 \pm 0.0090$ \\
& PAIL-PREF-D & $0.2165 \pm 0.2090$ & $0.9388 \pm 0.0682$ & $0.1211 \pm 0.1181$ & $0.9707 \pm 0.0354$ \\
\midrule
\multirow{4}{*}{Push-v2}
& SAIL        & $0.9634 \pm 0.0112$ & $0.8575 \pm 0.0383$ & $0.9634 \pm 0.0112$ & $0.8575 \pm 0.0383$ \\
& SAIL-PREF-D & $0.9666 \pm 0.0143$ & $0.8283 \pm 0.0267$ & $0.9479 \pm 0.0115$ & $0.8434 \pm 0.0262$ \\
& PAIL        & $0.3784 \pm 0.0687$ & $0.8943 \pm 0.0279$ & $0.3758 \pm 0.0460$ & $0.8838 \pm 0.0270$ \\
& PAIL-PREF-D & $0.3119 \pm 0.0684$ & $0.8959 \pm 0.0289$ & $0.4273 \pm 0.2070$ & $0.8325 \pm 0.0343$ \\
\bottomrule
\end{tabular}
\end{table*}

\begin{table}[t]

\centering

\footnotesize

\caption{Full TD3 hyperparameters used across all environments.}

\label{tab:appendix_td3_hyperparams}

\begin{tabularx}{\columnwidth}{@{}>{\raggedright\arraybackslash}p{0.42\columnwidth}X@{}}

\toprule

\textbf{Hyperparameter} & \textbf{Value} \\

\midrule

Discount factor $\gamma$ & 0.99 \\

Target update rate $\tau$ & 0.005 \\

Actor/critic learning rate & $1\times 10^{-3}$ \\

Optimizer & Adam \\

Batch size & 256 \\

Replay buffer size & 1,000,000 \\

Learning starts & 10,000 env steps \\

Train frequency & 1,000 env steps \\

Gradient steps per train call & 1,000 \\

Policy delay & 2 \\

Target policy noise $\sigma$ & 0.2 \\

Target noise clip & 0.5 \\

Exploration noise & Normal$(0,0.1)$ \\

Actor architecture & MLP [400, 300], ReLU \\

Critic architecture & Two Q-networks, MLP [400, 300], ReLU \\

Actor output activation & Tanh \\

Critic output activation & Linear \\

TD3 target value & $\min(Q_1,Q_2)$ \\

Reward source & Discriminator surrogate reward \\

\bottomrule

\end{tabularx}

\end{table}

\begin{table}[t]

\centering

\small

\caption{Full discriminator architecture and training settings.}

\label{tab:appendix_discriminator_settings}

\begin{tabularx}{\columnwidth}{@{}>{\raggedright\arraybackslash}p{0.48\columnwidth}X@{}}

\toprule

\textbf{Component / Hyperparameter} & \textbf{Value} \\

\midrule

Input & concat(state, action) \\

Observation input & Environment observation with time feature \\

Observation normalization & RunningMeanStd on observations only \\

Hidden layers & [256, 256] \\

Hidden activation & Tanh \\

Output & Scalar logit, no activation \\

Optimizer & Adam \\

Learning rate & $3\times 10^{-4}$ \\

Batch size & 256 \\

Update frequency & Every 500 env steps \\

Gradient steps per update & 10 \\

Entropy coefficient & 0.05 \\

Gradient penalty coefficient & 10.0 \\

Gradient penalty type & WGAN-GP on interpolated inputs \\

Base loss & BCE expert + BCE policy \\

Expert BCE target & 1 \\

Policy BCE target & 0 \\

\bottomrule

\end{tabularx}

\end{table}

\begin{table}[t]

\centering

\footnotesize

\caption{Online reward model settings.}

\label{tab:appendix_online_rm_settings}

\begin{tabularx}{\columnwidth}{@{}>{\raggedright\arraybackslash}p{0.48\columnwidth}X@{}}

\toprule

\textbf{Hyperparameter} & \textbf{Value} \\

\midrule

Input & concat(obs, action) \\

Observation input & Environment observation with time feature \\

Hidden layers & [256, 256] \\

Hidden activation & Tanh \\

Output & Scalar reward per timestep \\

Optimizer & AdamW \\

Learning rate & $3\times 10^{-4}$ \\

Weight decay & $1\times 10^{-4}$ \\

Training objective & Bradley--Terry BCE loss \\

Segment length & 50 timesteps \\

Maximum segments & 10,000 \\

Tie margin & 0.5 \\

Training frequency & Every 1,000 env steps \\

Gradient steps per RM update & 10 \\

Batch size & 256 preference pairs \\

Evaluation frequency & Every 10 RM updates \\

Rescore frequency & Every 20,000 env steps \\

Deactivation threshold & 0.55 \\

\bottomrule

\end{tabularx}

\end{table}

\begin{table}[t]
    \centering
    \caption{Environment-specific preference temperature 
    $\beta$ used for PAIL and its variants in both 
    the offline and online reward-model settings.}
    \label{tab:pref_beta}
    \begin{tabular}{l c}
        \toprule
        \textbf{Environment} & 
        $\boldsymbol{\beta_{\mathrm{pref}}}$ \\
        \midrule
        HalfCheetah-v2 & 1.0  \\
        Walker2d-v2    & 1.0  \\
        Ant-v2         & 5.0  \\
        Swimmer-v2     & 50.0 \\
        Reach-v2 (Meta-World) & 1.0 \\
        \bottomrule
    \end{tabular}
\end{table}

\begin{table}[t]
\centering
\footnotesize
\caption{Meta-World \texttt{reach-v2} setup: environment, SAC teacher, and offline preference reward model.}
\label{tab:reach-setup}
\begin{tabularx}{\columnwidth}{@{}>{\raggedright\arraybackslash}p{0.42\columnwidth}X@{}}
\toprule
\textbf{Setting} & \textbf{Value} \\
\midrule
\multicolumn{2}{@{}l}{\textbf{Environment}}\\
Benchmark & Meta-World v2.0.0, MT1 \texttt{reach-v2} \\
Simulator & MuJoCo 2.1.0 (mujoco-py 2.1.2.14), gym 0.21.0 \\
Observation / action & 39-D (+ time feature) / 4-D \\
Horizon & 500 steps \\
Success criterion & $\lVert p_{\text{tcp}}-g\rVert\le 0.05$ at any step \\
Train / eval goals & 50 goals per pool; eval on held-out pool \\
\midrule
\multicolumn{2}{@{}l}{\textbf{SAC teacher (demonstration)}}\\
Architecture & MLP [256, 256], ReLU \\
Learning rate & $3\times10^{-4}$ \\
Batch size / buffer & 256 / $10^6$ \\
$\gamma$ / $\tau$ & 0.99 / 0.005 \\
Entropy coefficient & Automatic \\
Training steps & 20,000 (checkpoint at 17,000) \\
Demonstrations & 30 episodes (15,000 transitions) \\
\midrule
\multicolumn{2}{@{}l}{\textbf{Offline preference Reward Model (PEBBLE)}}\\
Ensemble & 3 members, MLP [256, 256, 256], LeakyReLU \\
Segment length & 50 \\
Queries & 50 pairs every 5,000 steps \\
Optimizer / learning rate & Adam / $3\times10^{-4}$ \\
Checkpoints & 325k (main), 150k (ablation) \\
\bottomrule
\end{tabularx}
\end{table}

\begin{table}[t]
\centering
\footnotesize
\setlength{\tabcolsep}{2.5pt}
\caption{Preference-loss coefficients per environment. Swimmer entries give SAIL / PAIL variants. Shared across all environments: TAC-D temperature $T=1$ ($\alpha=1$), tie $\epsilon=0$, 16 TAC-D pairs; PREF-Q uses 4 trajectory pairs, $T_Q=1$. }
\label{tab:pref-coeffs}
\begin{tabular}{@{}lcccccc@{}}
\toprule
& \textbf{HC} & \textbf{Ant} & \textbf{Swim.} & \textbf{Walk.} & \textbf{Hop.} & \textbf{Reach} \\
\midrule
$\lambda_P$ (PREF-D) & 0.1 & 0.1 & 0.05 / 0.5 & 0.1 & 0.03 & 0.1 \\
PREF-D pairs Batch & 16 & 32 & 32 & 32 & 32 & 16 \\
$\lambda_T$ (TAC-D) & 0.5 & 0.5 & 0.05 / 0.5 & 0.1 & 0.03 & 0.5 \\
$\lambda_Q$, offline RM & 0.05 & 0.05 & 0.05 & 0.05 & 0.05$ $ & 0.05 \\
$\lambda_Q$, online RM & 0.1 & 0.1 & 0.1 & 0.1 & 0.1 & 0.05 \\
\bottomrule
\end{tabular}
\\[2pt]
{\scriptsize $ $0.03 for SAIL-PREF-Q. Interval = apply PREF-Q on every $m$-th critic step.}
\end{table}

\begin{table}[t]
\centering
\footnotesize
\caption{Pretrained preference reward models, trained once with PEBBLE for Mujoco Domains and Meta-World Reach}
\label{tab:pebble-rm}
\begin{tabularx}{\columnwidth}{@{}>{\raggedright\arraybackslash}p{0.27\columnwidth}XX@{}}
\toprule
Segment source & \multicolumn{2}{>{\raggedright\arraybackslash}p{0.66\columnwidth}}{PEBBLE agent's own SAC rollouts} \\
Labels & \multicolumn{2}{>{\raggedright\arraybackslash}p{0.66\columnwidth}}{scripted, noiseless teacher: higher undiscounted GT return over a 50-step segment ($\beta=-1$, $\gamma=1$, no mistakes, skips or ties)} \\
Query selection & ensemble disagreement & uniform \\
Queries per round & 128 & 50 every 5k steps \\
Total queries & 500 & 1{,}400 (150k) / 3{,}150 (325k) \\
Ensemble use & 3 members; one used & 3 members; mean \\
Episode score $J_{\text{RM}}$ & \multicolumn{2}{>{\raggedright\arraybackslash}p{0.66\columnwidth}}{sum of $\hat r$ over the full episode, computed once at insertion} \\
\bottomrule
\end{tabularx}
\end{table}

\begin{table}[t]
\centering
\caption{\textbf{Network inputs and gradient flow} in the Push backbone
(TQC $+$ $D(\bar h(s))$ $+$ 1-step target). With $D(s,a)$ on raw inputs, all 17
TD3 arms stayed at $\le$0.009 held-out success, so $D$ reads the detached
critic features $h_\theta(s)$ \cite{haldar2023watch}, without the action.}
\label{tab:push-networks}
\footnotesize
\setlength{\tabcolsep}{3pt}
\begin{tabularx}{\columnwidth}{@{}>{\raggedright\arraybackslash}p{0.22\columnwidth}>{\raggedright\arraybackslash}p{0.28\columnwidth}>{\raggedright\arraybackslash}X@{}}
\toprule
Component & Input & Architecture \\
\midrule
Actor $\pi$ & $s\in\mathbb{R}^{40}$ & $40\!\to\!256\!\to\!256$ ReLU, tanh-Gaussian (4-D) \\
Critic trunk $h_\theta$ & $s\in\mathbb{R}^{40}$ & Linear$(40,50)$, LayerNorm, tanh \\
Critic heads $Z_{\phi_{1,2}}$ & $[h_\theta(s),a]\in\mathbb{R}^{54}$ & $54\!\to\!256\!\to\!256\!\to\!25$ ReLU, $\times2$ \\
Target critic & as critic & Polyak, $\tau=0.005$ \\
Discriminator $D_\psi=\sigma(f_\psi)$ & $\bar h(s)=\mathrm{sg}[h_\theta(s)]\in\mathbb{R}^{50}$ & running-norm, $50\!\to\!256\!\to\!256\!\to\!1$ tanh \\
Imitation reward & $\bar h(s_t)$ & $r_D=-\log(1-D_\psi(\bar h(s_t))+10^{-8})$ \\
TD target & $s_{t+1}$, $a'\sim\pi$ & $r_D+\gamma(1-d)[z'_{(1..46)}-\alpha\log\pi]$ \\
Reward models & $o\in\mathbb{R}^{39}$, $a\in\mathbb{R}^4$ & Table~\ref{tab:push-teacher-data} \\
\bottomrule
\end{tabularx}

\vspace{2pt}
\raggedright\scriptsize
The 1-step TQC target is the original SAIL target. Rescue settings: $D$ entropy 0.01,
gradient penalty 10, and a 25k teacher buffer that holds all 50 demonstrations
(Reach: 1{,}000). 
\end{table}

\begin{table}[t]
\centering
\caption{\textbf{PREF-D} in Push-v2.}
\label{tab:push-prefd}
\footnotesize
\begin{tabularx}{\columnwidth}{@{}>{\raggedright\arraybackslash}p{0.2\columnwidth}>{\raggedright\arraybackslash}X>{\raggedright\arraybackslash}X@{}}
\toprule
 & Original (Reach-v2) & Used on Push \\
\midrule
Objective & \multicolumn{2}{>{\raggedright\arraybackslash}X}{$\mathcal{L}_{\text{PREF-D}}=\mathbb{E}\log(1+e^{-(J_D(\tau^+)-J_D(\tau^-))})$, added to $\mathcal{L}_D$} \\
Trajectory score $J_D$ & $\sum_t r_D(s_t)$ & $\frac1T\sum_t r_D(s_t)$ \\
Weight $\lambda_P$ & 0.1 & 0.1 \\
Pairs per D step & 16 & 16 (every D step: 10 per 500 env steps) \\
Pool & demos $+$ promoted, $\le500$ & same ($q_{0.75}$ pruning above 500) \\
Pair order (label) & RM trajectory score & RM score (BPref offline / online RM; online: GT demo ordering until the first RM rescore, $\approx$3k steps) \\
Updated parameters & $D_\psi$ & $D_\psi$ only (features detached) \\
\bottomrule
\end{tabularx}
\end{table}

\begin{table}[t]
\centering
\caption{\textbf{PREF-Q} on Push.}
\label{tab:push-qpref}
\footnotesize
\begin{tabularx}{\columnwidth}{@{}>{\raggedright\arraybackslash}p{0.2\columnwidth}>{\raggedright\arraybackslash}X>{\raggedright\arraybackslash}X@{}}
\toprule
 & Original & Used on Push \\
\midrule
Objective & \multicolumn{2}{>{\raggedright\arraybackslash}X}{$\lambda_Q\,\mathbb{E}\log(1+\exp(-(\bar Q_{\tau^+}-\bar Q_{\tau^-})/T_Q))$, added to the critic loss} \\
Per-step Q & TD3 $\min(Q_1,Q_2)$ & TQC mean over $2\times25$ quantiles \\
Trajectory score & $\bar Q_\tau=\frac1T\sum_t Q$ & same \\
Temperature $T_Q$ & 1 & 36 \\
Weight $\lambda_Q$ & 0.05 & 1.8 \\
Pairs / interval & 4 / every 50th gradient step & same \\
Pool & last 500 training episodes, RM-scored & same \\
Guard & off if logit mean $<-0.3$ for 3 checks (after peak $\ge1$) & same (acts on tempered logit) \\
Updated parameters & critic & critic heads $+$ trunk; target unchanged \\
\bottomrule
\end{tabularx}
\end{table}

\begin{table}[t]
\centering
\caption{\textbf{TAC-D} on Push}
\label{tab:push-tacd}
\footnotesize
\begin{tabularx}{\columnwidth}{@{}>{\raggedright\arraybackslash}p{0.2\columnwidth}>{\raggedright\arraybackslash}X>{\raggedright\arraybackslash}X@{}}
\toprule
 & Original & Used on Push \\
\midrule
Objective & \multicolumn{2}{>{\raggedright\arraybackslash}X}{$\mathcal{L}_{\text{TAC}}=1-\mathbb{E}[y\tanh(\Delta J_D/T)]$, $y=\mathrm{sign}(\Delta J_{\text{RM}})$, added to $\mathcal{L}_D$} \\
Score / temperature & $\sum_t r_D$, $T=1$ & $\sum_t r_D$, $T=500$ ($\equiv$ per-step mean) \\
Weight $\lambda_T$ & 0.5 & 0.5 \\
Pairs per D step & 16 & 16 \\
Pool & 50 demos $+$ last 200 episodes & same (all episodes, unfiltered) \\
Label & RM order, tie $\epsilon=0$ & same \\
Online gating & --- & off until the RM is active and the pool is rescored \\
Updated parameters & $D_\psi$ & $D_\psi$ only \\
\bottomrule
\end{tabularx}
\end{table}

\begin{table}[t]
\centering
\footnotesize
\caption{Meta-World \texttt{push-v2} setup: environment, TQC teacher, offline
preference reward model, and online reward model.}
\label{tab:push-teacher-data}
\begin{tabularx}{\columnwidth}{@{}>{\raggedright\arraybackslash}p{0.42\columnwidth}X@{}}
\toprule
\textbf{Setting} & \textbf{Value} \\
\midrule
\multicolumn{2}{@{}l}{\textbf{Environment}}\\
Benchmark & Meta-World MT1 \texttt{push-v2} \\
Observation / action & 39-D (+ time feature) / 4-D \\
Horizon & 500 steps \\
Train / eval goals & 50 goals per pool; eval on held-out pool \\
\midrule
\multicolumn{2}{@{}l}{\textbf{TQC teacher (demonstration)}}\\
Learning rate & $3\times10^{-4}$ \\
Batch size / buffer & 256 / $10^6$ \\
$\gamma$ / $\tau$ & 0.99 / 0.005 \\
Entropy coefficient & 0.1 (fixed) \\
Training steps & $3\times10^6$ (checkpoint at 1.7M; 200k, 800k, 2.2M for ablation) \\
Demonstrations & 50 episodes (25,000 transitions), unfiltered \\
\midrule
\multicolumn{2}{@{}l}{\textbf{Offline preference Reward Model (PEBBLE)}}\\
Ensemble & 3 members, MLP [256, 256, 256], LeakyReLU \\
Segment length & 50 \\
Queries & 50 pairs every 15,000 steps \\
Optimizer / learning rate & Adam / $3\times10^{-4}$ \\
Checkpoint & 2M steps (6,650 labels) \\
\midrule
\multicolumn{2}{@{}l}{\textbf{Online Reward Model}}\\
Model & MLP [256, 256], tanh \\
Segment length & 50 \\
Updates & 10 $\times$ 256 pairs every 1,000 steps \\
Optimizer / learning rate & AdamW / $3\times10^{-4}$ \\
Activation & held-out accuracy $\ge 0.60$ (off $<0.55$) \\
\bottomrule
\end{tabularx}
\end{table}

\begin{table}[t]
\centering
\small
\caption{Push-v2 TQC teacher checkpoints used for the main experiments and the teacher-quality ablation.}
\label{tab:push-checkpoints}
\setlength{\tabcolsep}{4pt}
\begin{tabular}{@{}lcccc@{}}
\toprule
\textbf{Checkpoint} & \textbf{Demo return} & \textbf{Demo SR} & \textbf{\# Traj.} & \textbf{Teacher SR} \\
\midrule
200k  & $473.8 \pm 346.0$   & 0/50  & 50 & 0.00 \\
800k  & $1467.4 \pm 895.7$  & 6/50  & 50 & 0.08 \\
\textbf{1.7M} (main) & $2626.6 \pm 1664.5$ & 31/50 & 50 & 0.55 \\
2.2M  & $4385.1 \pm 778.1$  & 48/50 & 50 & 0.97 \\
\bottomrule
\end{tabular}
\end{table}

\begin{figure*}[t]
\centering
\includegraphics[width=\textwidth]{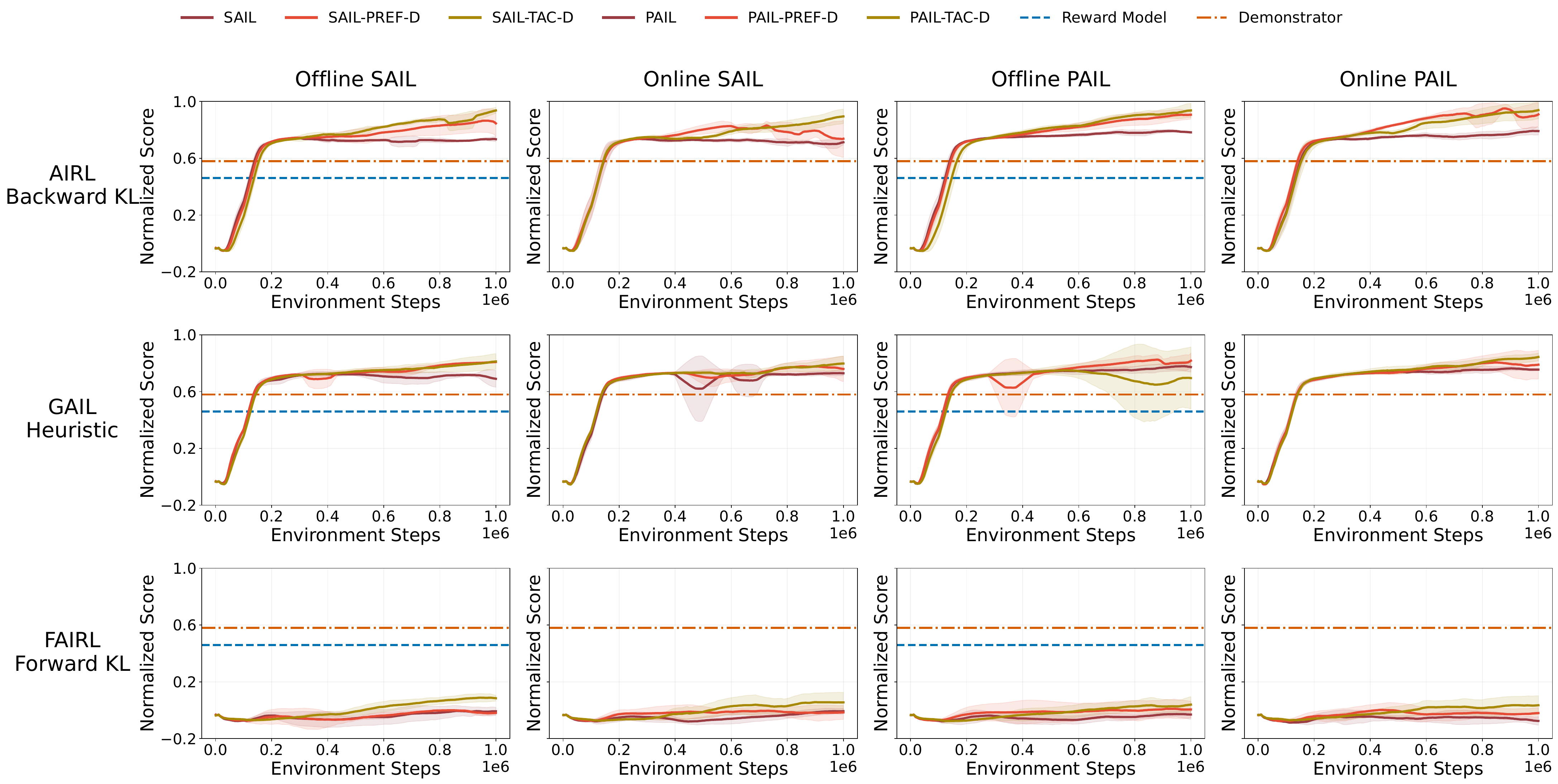}
\caption{Effect of discriminator reward functions on SAIL- and PAIL-based variants for Half Cheetah domain. Across offline and online settings, the overall performance trends observed with the Jensen--Shannon (JS) reward remain consistent across alternative reward formulations such as AIRL and GAIL-Heuristic, while the forward KL (FAIRL) reward fails uniformly across all variants due to its inverted reward structure.}
\label{fig:reward_function_ablation}
\vspace{-10pt}
\end{figure*}

\begin{figure*}[t] \centering \includegraphics[width=\textwidth]{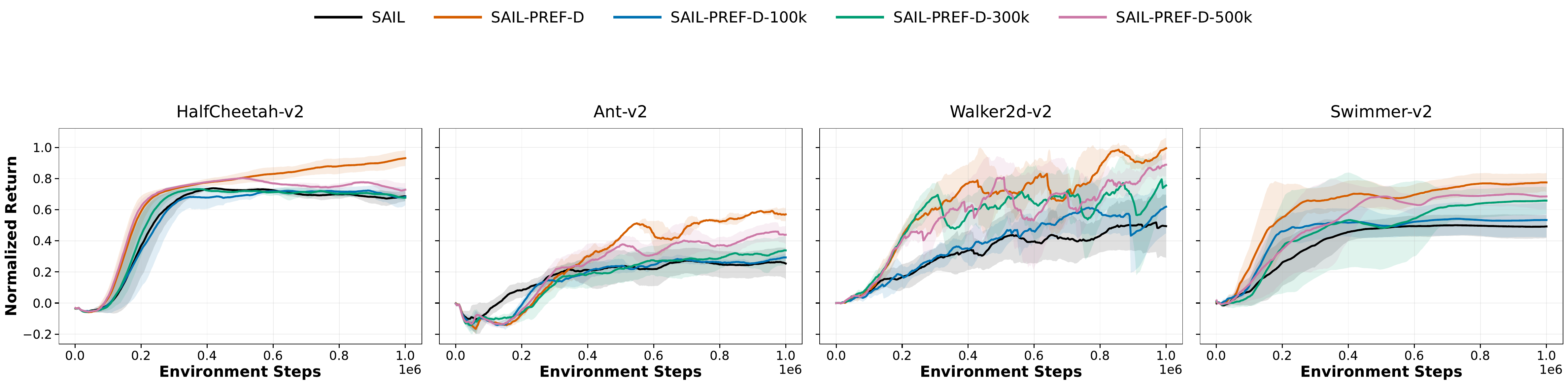} \caption{Learning curves comparing different early stopping thresholds for \textsc{SAIL-PREF-D} on four MuJoCo environments. Preference learning is terminated after collecting \textbf{100k}, \textbf{300k}, or \textbf{500k} preference labels, after which the policy is trained using only the imitation objective. The original \textsc{SAIL} baseline and \textsc{SAIL-PREF-D} without early stopping are included for comparison. Continuing preference learning throughout training generally achieves the highest final normalized return, whereas early stopping often results in lower performance.} \label{fig:early_stopping_ablation} \end{figure*}

\clearpage

\balance

\end{document}